\documentclass[preprint,12pt]{elsarticle}

\graphicspath{ {./figures/} }
\usepackage{hyperref}
\usepackage{xurl}
\usepackage{float}
\usepackage{apalike}
\usepackage{booktabs}
\usepackage{longtable}
\usepackage{pdflscape}
\usepackage{multirow}
\usepackage{array}
\usepackage{graphicx}
\usepackage{amsmath}
\usepackage{amssymb}
\usepackage{comment}
\usepackage{xcolor}
\usepackage{algorithm}
\usepackage{algpseudocode}
\usepackage{adjustbox}

\restylefloat{figure}
\floatstyle{plaintop}
\restylefloat{table}

\newcommand{\ours}{\textsc{SQLConsensus}}

\usepackage{tcolorbox}
\tcbuselibrary{skins}
\newtcolorbox{promptbox}{enhanced, sharp corners, colback=white, colframe=black, boxrule=0.4pt,
  left=6pt, right=6pt, top=3pt, bottom=3pt, width=0.9\linewidth, enlarge left by=0.05\linewidth,
  before skip=8pt, after skip=8pt, fontupper=\linespread{1}\selectfont\small, segmentation style={solid, black, line width=0.4pt}}

\newcommand{\ph}[1]{\texttt{[#1]}}
\newcommand{\bq}{\texttt{\textasciigrave\textasciigrave\textasciigrave}}

\usepackage{listings}
\lstnewenvironment{prompttext}{\lstset{basicstyle=\ttfamily\scriptsize, breaklines=true, breakatwhitespace=true, columns=fullflexible, keepspaces=true, showstringspaces=false, aboveskip=2pt, belowskip=2pt}}{}

\journal{Expert Systems with Applications}
\biboptions{authoryear}

\begin{document}
\begin{frontmatter}

\begin{titlepage}
\begin{center}
\vspace*{1cm}

\textbf{ \large SQLConsensus: Confidence Estimation in Text-to-SQL from Structural and Execution Agreement}

\vspace{1.5cm}

Jaeyun Park$^a$ (\href{mailto:jaeyunpark@khu.ac.kr}{jaeyunpark@khu.ac.kr}), Yongbin Choi$^a$ (\href{mailto:yongbinchoi@khu.ac.kr}{yongbinchoi@khu.ac.kr}), Donghee Choi$^{b,*}$ (\href{mailto:dchoi@pusan.ac.kr}{dchoi@pusan.ac.kr}), Mujeen Sung$^{a,*}$ (\href{mailto:mujeensung@khu.ac.kr}{mujeensung@khu.ac.kr}) \\

\hspace{10pt}

\begin{flushleft}
\small  
$^a$ Department of Artificial Intelligence, Kyung Hee University, 1732 Deogyeong-daero, Giheung-gu, Yongin-si, Gyeonggi-do 17104, Republic of Korea \\
$^b$ School of Computer Science and Engineering, Pusan National University, 2 Busandaehak-ro 63beon-gil, Geumjeong-gu, Busan 46241, Republic of Korea \\
$^*$ Corresponding authors.

\vspace{1cm}
\textbf{Corresponding authors:} \\
Donghee Choi \\
School of Computer Science and Engineering, Pusan National University, 2 Busandaehak-ro 63beon-gil, Geumjeong-gu, Busan 46241, Republic of Korea \\
Tel: +82 51 510 2218 \\
Email: dchoi@pusan.ac.kr \\

Mujeen Sung \\
Department of Artificial Intelligence, Kyung Hee University, 1732 Deogyeong-daero, Giheung-gu, Yongin-si, Gyeonggi-do 17104, Republic of Korea \\
Tel: +82 31 201 3757 \\
Email: mujeensung@khu.ac.kr

\end{flushleft}        
\end{center}
\end{titlepage}

\title{SQLConsensus: Confidence Estimation in Text-to-SQL from Structural and Execution Agreement}

\author[label1]{Jaeyun Park}
\ead{jaeyunpark@khu.ac.kr}

\author[label1]{Yongbin Choi}
\ead{yongbinchoi@khu.ac.kr}

\author[label2]{Donghee Choi\corref{cor1}}
\ead{dchoi@pusan.ac.kr}

\author[label1]{Mujeen Sung\corref{cor1}}
\ead{mujeensung@khu.ac.kr}

\cortext[cor1]{Corresponding author.}
\address[label1]{Department of Artificial Intelligence, Kyung Hee University, 1732 Deogyeong-daero, Giheung-gu, Yongin-si, Gyeonggi-do 17104, Republic of Korea}
\address[label2]{School of Computer Science and Engineering, Pusan National University, 2 Busandaehak-ro 63beon-gil, Geumjeong-gu, Busan 46241, Republic of Korea}

\begin{abstract}
While large language models (LLMs) translate natural language questions into Structured Query Language (SQL) with strong accuracy, an incorrect query often executes without error and returns results that users cannot distinguish from correct ones. Reliable deployment thus requires flagging uncertain outputs for review. We address confidence estimation for Text-to-SQL, the task of assigning each generated query a score that reflects how likely it is to answer the question. Existing estimators derive the score from agreement among generated queries but measure it on a single side, either the recurrence of their clauses or their execution results. Clauses that recur in queries returning different results can still raise confidence in an incorrect prediction, and identical results on one database do not show that two queries reach them in the same way. To overcome these limitations, we propose \textbf{\ours{}}, which estimates the confidence from both structure and execution, comparing the clause forms of the generated queries only among those that return the result of the prediction. Across four LLMs on two general-domain benchmarks and one clinical-domain benchmark with two databases, \ours{} improves the area under the receiver operating characteristic curve (AUROC) over the strongest baseline by 7.0 points on average and makes the fewest errors among its 10\% most confident queries in fourteen of the sixteen settings. Analyses show that removing either structure or execution lowers the mean AUROC.

\end{abstract}


\end{frontmatter}

\section{Introduction}
\label{sec:introduction}

Large language models (LLMs) have improved Text-to-SQL, which translates a question into a Structured Query Language (SQL) query over a relational database~\citep{pourreza2025chasesql, liu2025survey}. Natural language interfaces built on it let users without SQL expertise query such data directly, as when a clinician counts the patients who received a drug or an analyst summarizes quarterly sales, and decisions such as selecting a patient cohort or planning a budget then rest on the returned rows~\citep{lee2022ehrsql}. LLMs, however, do not reliably signal whether a generated query is correct~\citep{stengel2023calibrated, liu2025calibrating}, and a wrong query typically still executes and yields seemingly valid rows. Consequently, correct and incorrect outputs look alike to the user, and even a highly accurate system may fail without any warning.

Reliable deployment therefore requires confidence estimation, which scores how likely each prediction is to be correct. A system can then return trustworthy predictions directly and refer the rest to an analyst or a domain expert for review~\citep{richardson2026predicts, chen2025reliable}. This safeguard works only if correct predictions score higher than incorrect ones, a property referred to as discrimination. Without it, errors reach the user while accurate outputs are held back, which makes discrimination the primary requirement for a confidence estimator in this setting.

\begin{figure*}[t]
\centering
\includegraphics[width=\textwidth]{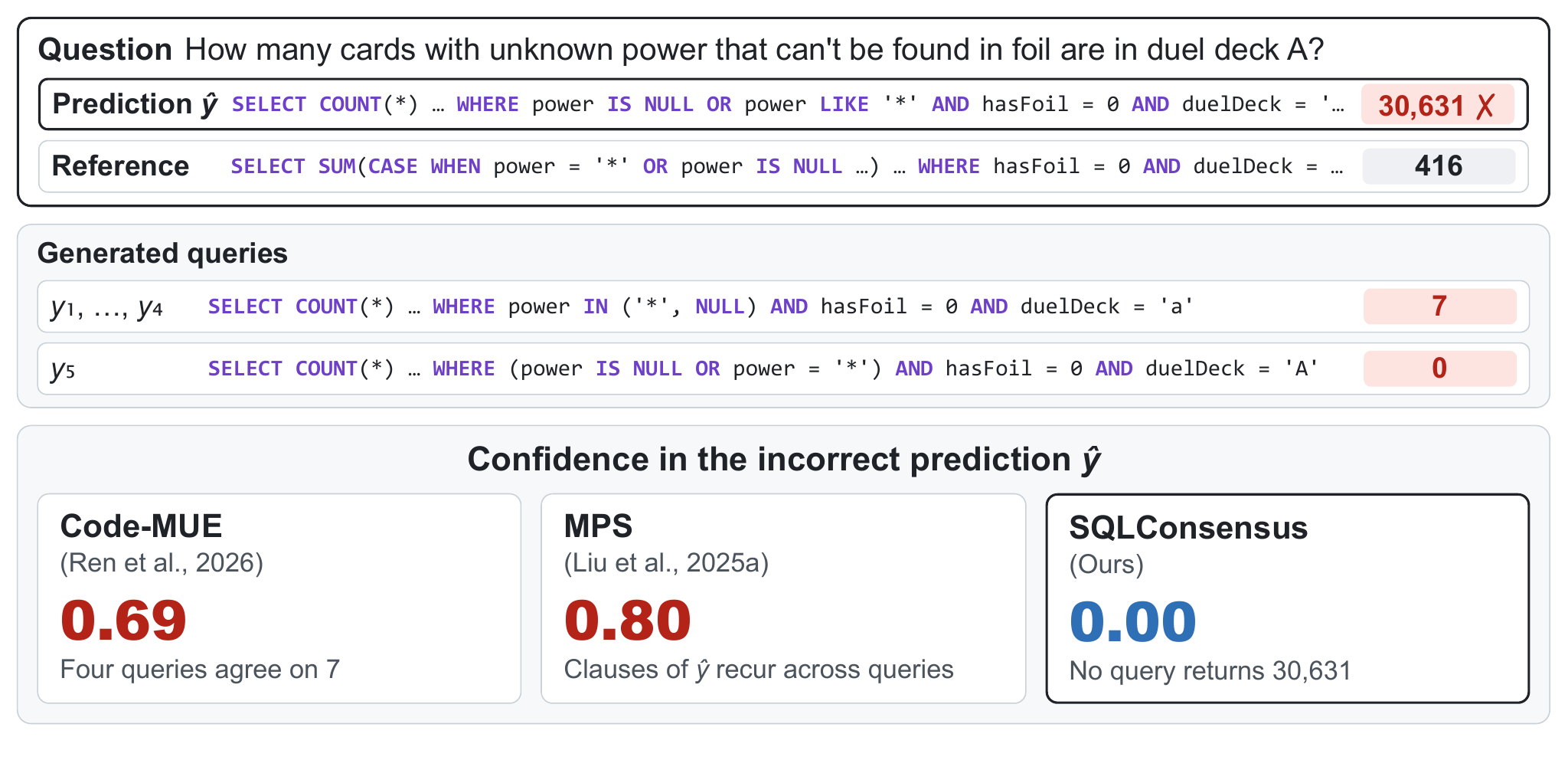}
\caption{Confidence that Code-MUE, MPS, and \ours{} assign to an incorrect prediction that returns 30,631 instead of the reference result 416, while no generated query returns its result. \ours{} assigns lower confidence to this incorrect prediction.}
\label{fig:motivating_example}
\end{figure*}

A common basis for such a score is the agreement among queries sampled for the same question~\citep{wang2023self}. Code-MUE measures it by grouping the samples by their execution behavior~\citep{ren2026code}, and Multivariate Platt Scaling (MPS) by how often the prediction's clauses recur across them~\citep{liu2025calibrating}. Each estimator thus reads one side of the samples in isolation, either their results or their clauses. Samples that concentrate on one result raise the agreement that Code-MUE measures even when the prediction returns a different one, and clauses shared with queries returning other results still raise the MPS score. Figure~\ref{fig:motivating_example} shows a case from the general-domain Text-to-SQL benchmark BIRD~\citep{li2023bird} in which both fail. Without a pair of parentheses, the prediction counts 30,631 cards instead of 416. The samples split into other results, yet Code-MUE and MPS assign the prediction 0.69 and 0.80.

To overcome these limitations, we propose \ours{}, a confidence estimator that considers both structure and execution. On the structural side, it measures how consistently the generated queries form each clause and verifies the prediction clause by clause against the question. On the execution side, this comparison is restricted to the execution-agreeing queries, those that yield the same rows as the prediction when it returns at least one row. In code generation, programs that produce identical outputs are treated as semantically equivalent, and grouping them on that basis serves both to select the final solution~\citep{li2022competition, shi2022natural, chen2022codet, ni2023lever, to2024functional} and to estimate its uncertainty~\citep{sharma2025assessing, valentin2026incoherence, ren2026code, he2026using}. Text-to-SQL admits the same practice, since running each query on its target database identifies the samples that reach the same answer as the prediction. However, execution on a single database only approximates semantic equivalence. A shared clause form among these samples further indicates that they reach the answer in the same way. In Figure~\ref{fig:motivating_example}, no generated query returns the prediction's result, so the clauses that the samples share with it do not count as support, and \ours{} assigns the prediction a confidence of 0.00.

We evaluate \ours{} with four LLMs on the general-domain benchmarks BIRD and Spider~\citep{li2023bird, yu2018spider} and on the clinical benchmark EHRSQL~\citep{lee2022ehrsql}, whose questions concern hospital records in the Medical Information Mart for Intensive Care (MIMIC-III)~\citep{johnson2016mimic} and the eICU Collaborative Research Database (eICU)~\citep{pollard2018eicu}. The baselines are estimators based on the model's own judgment, generation probabilities, and agreement among sampled queries. Discrimination is measured by the area under the receiver operating characteristic curve (AUROC), the probability that a correct prediction receives higher confidence than an incorrect one, and selective prediction by the error rate among the 10\% most confident predictions. In all sixteen settings, \ours{} reaches an AUROC 8.6 points above the strongest estimator based on execution agreement on average and 11.5 points above the best one based on structural agreement. When only this top 10\% is returned, \ours{} makes the fewest errors in all but two settings. A component analysis further shows that removing either execution or structure lowers AUROC, by 8.35 and 2.28 points on average, and that restricting the clause comparison to the execution-agreeing queries strengthens the structural score by 1.97 to 10.28 points. The two signals thus complement each other once clauses are compared only among queries that reach the same answer.
\section{Related Works}
\label{sec:related_works}

\subsection{Confidence Estimation in Text-to-SQL}

Confidence estimation assigns each output of a language model a score of how likely it is to be correct~\citep{geng2024survey}, and related detectors flag hallucinated outputs~\citep{heo2025halucheck, kong2025halugnn}. Error detection and selective prediction rely on its discrimination---the extent to which correct outputs score higher than incorrect ones---which studies of uncertainty in language models assess by how well the scores rank the outputs~\citep{lin2024generating}. The former quantifies it by AUROC~\citep{hendrycks2016baseline}, and the latter withholds the least confident predictions and reports the risk, the error rate among those retained, at each coverage~\citep{chow1970optimum, geifman2017selective, csensoy2025risk}. Following this view, the present work treats discrimination as the primary criterion and assesses it with AUROC, together with the risk at fixed coverage levels.

In Text-to-SQL, confidence estimates support error detection and the deferral of uncertain queries~\citep{somov2025confidence, chen2025reliable, richardson2026predicts}. For a single query, existing estimators use its token probabilities~\citep{stengel2023calibrated, maleki2026confidence}, the certainty that the model states or the probability of its positive judgment~\citep{tian2023verbal, ptrue2022language}, and classifiers trained on labeled queries~\citep{hasson-guo-2026-node}. MPS calibrates how often each clause of the prediction recurs across sampled queries and combines these frequencies linearly~\citep{liu2025calibrating}, so that agreeing clauses can offset a disagreeing one. Generated queries are also checked and repaired before they are returned, often clause by clause~\citep{chen2023error, chen2025sqlcritic, qiu2025bridging, shen2025understanding, li2026g2sql}.

\subsection{Agreement among Sampled Generations}

Self-consistency samples several reasoning paths for the same input and takes the majority answer~\citep{wang2023self}, and the agreement among such samples has since served as a confidence score~\citep{lin2024generating}. Later variants let the model choose the most consistent free-form answer~\citep{chen2023universal}, weight the votes by the model's own confidence~\citep{taubenfeld2025confidence}, let several agents cross-examine one another's reasoning before they settle on an answer~\citep{shi2025mitigating, huang2026socratic}, or flag statements that the samples do not support~\citep{manakul2023selfcheckgpt}, and the agreement of reasoning across rollouts also enters the reward when a model is trained by reinforcement learning~\citep{son2026improving}. The answers tend to agree when the model is certain and to diverge when it is not, and the criterion by which two of them count as equal determines what this signal reflects. Semantic entropy groups those that entail each other and measures the entropy over the resulting groups~\citep{kuhn2023semantic, farquhar2024semantic}. DINCO combines the model's judgment of an answer and of self-generated alternatives with how often the samples agree~\citep{dinco2026calibrating}. In code generation, sampled programs count as equal when they behave identically on test inputs or under symbolic execution. Grouping them on this basis first served to select the final solution~\citep{li2022competition, shi2022natural, chen2022codet, ni2023lever, to2024functional}, and the resulting agreement has since been used to indicate correctness~\citep{sharma2025assessing, valentin2026incoherence, ren2026code, he2026using}. Programs can also be compared by their tokens, syntax trees, and data flow without being executed~\citep{li2024showing}.

Text-to-SQL systems likewise select the final query from several candidates by the majority of their execution results or by a trained selector~\citep{pourreza2025chasesql, dong2023c3, li2025pet, gao2024preview}, but they return no score of whether the selected query can be trusted. Agreement-based estimators compare sampled queries by their referenced tables and columns and by their execution results~\citep{maleki2026confidence, bhattacharjya2024consistency}, or by the similarity of their text, embeddings, and clauses~\citep{simba2025simba}, building on similarity measures developed for SQL queries~\citep{kul2018similarity}, and like MPS they count every sample, including those with a different result. Identical results do not establish equivalence on a single database~\citep{zhong2020semantic, yang2025automated}, since equivalence requires reasoning over all database instances~\citep{he2024verieql, wang2024qed}. \ours{} adopts both criteria for SQL queries, comparing them by their clause structure and by their execution results. It compares clause forms only among the execution-agreeing queries, which breaks ties in execution agreement, and checks each clause against the question.

\section{Problem Formulation}
\label{sec:problem}

\subsection{Text-to-SQL Prediction}

A database instance is denoted by $\mathcal{D}$, and its schema $\mathcal{S}$ lists the tables of the database and the columns of each table. Some benchmarks also provide auxiliary evidence $e$, a short text that explains domain terms or values used in the question. Given a natural-language question $q$ and, when available, the evidence $e$, the model input is

\begin{equation}
    x=(q,\mathcal{S},e).
    \label{eq:task_input}
\end{equation}

A Text-to-SQL generator parameterized by $\theta$ defines a conditional distribution $p_{\theta}(y\mid x)$ over SQL queries $y$. The primary prediction $\hat{y}$ is obtained by greedy decoding. To estimate the confidence of $\hat{y}$, we additionally draw $N$ queries under one fixed sampling configuration,

\begin{equation}
    \mathbf{Y}_{x}=(\hat{y},y_1,\ldots,y_N),
    \qquad
    y_i\sim p_{\theta}(\cdot\mid x;\tau,\rho),\quad i=1,\ldots,N,
    \label{eq:sampled_queries}
\end{equation}

where $\tau>0$ is the sampling temperature and $\rho$ is the nucleus sampling threshold~\citep{holtzman2019curious}. We refer to $y_1,\ldots,y_N$ as the generated queries. The sequence $\mathbf{Y}_{x}$ keeps repeated generations, since their multiplicity is evidence of agreement.

\subsection{Correctness and Confidence Objective}

Executing an SQL query on $\mathcal{D}$ returns its result, a table of rows. The reference SQL is denoted by $y^{*}$, and executing $y^{*}$ and $\hat{y}$ on $\mathcal{D}$ returns the results $r$ and $\hat{r}$, respectively. The correctness label of $\hat{y}$ is

\begin{equation}
    z(x,\hat{y})=
    \mathbf{1}\!\left[\hat{r}\equiv r\right],
    \label{eq:execution_correctness}
\end{equation}

where $\equiv$ denotes the comparison of two results used in the official evaluation of each benchmark. The labels of the test questions are used only for evaluation, and those of 100 training questions per benchmark serve only to select the weight $\lambda$ (Section~\ref{sec:experimental_setup}).

A confidence estimator $f$ maps the input and the query sequence to a score $\widehat{c}(x)=f(x,\mathbf{Y}_{x})\in[0,1]$. For two inputs $x$ and $x'$ whose predictions are correct and incorrect, respectively, the objective is to maximize the probability that

\begin{equation}
    \widehat{c}(x) > \widehat{c}(x'),
    \qquad z(x,\hat{y})=1,\quad z(x',\hat{y}')=0,
    \label{eq:confidence_objective}
\end{equation}

which is the quantity measured by AUROC.

\section{SQLConsensus}
\label{sec:sqlconsensus}

\begin{figure}[t]
    \centering
    \includegraphics[width=\textwidth]{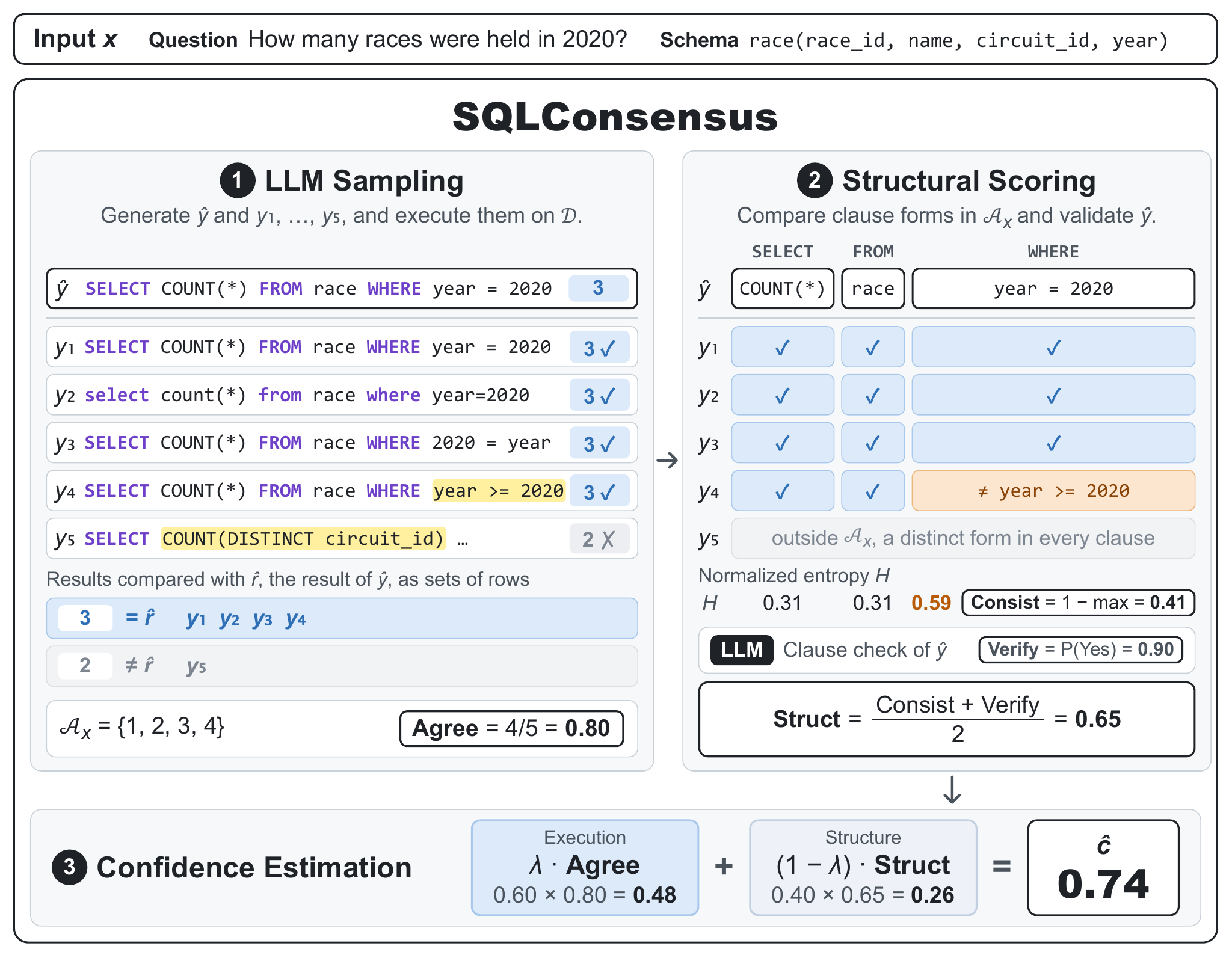}
    \caption{Overview of \ours{} for one input.}
    \label{fig:sqlconsensus_overview}
\end{figure}

\ours{} combines structure and execution to estimate the confidence of the primary prediction $\hat{y}$. On the execution side, $\mathrm{Agree}(x)$ of Eq.~\eqref{eq:result_agreement} is the share of execution-agreeing queries in $\mathcal{A}_{x}$, and these queries supply the clause forms that the structural side compares. On the structural side, the clause consistency measures how the generated queries spread over the forms of each clause, counting every query outside $\mathcal{A}_{x}$ as a distinct form, and the validation score checks $\hat{y}$ clause by clause against the question. Figure~\ref{fig:sqlconsensus_overview} illustrates the procedure for one input, and Table~\ref{tab:sqlconsensus_notation} summarizes the quantities.

\begin{table}[t]
\centering
\caption{Notation used in the definition of \ours{}.}
\label{tab:sqlconsensus_notation}
\begin{tabular}{lp{9.5cm}}
\toprule
Symbol & Meaning \\
\midrule
$\hat{y}$ & Primary SQL prediction for input $x$. \\
$y_1,\ldots,y_N$ & Generated queries for input $x$ (Eq.~\eqref{eq:sampled_queries}). \\
$\sigma_\ell(y)$ & Normalized form of clause $\ell$ in query $y$. \\
$\mathcal{L}_{x}$ & Clause types that appear in any query of $\mathbf{Y}_{x}$. \\
$\mathcal{A}_{x}$ & Agreement set, the indices of the execution-agreeing queries (Eq.~\eqref{eq:result_agreement_set}). \\
$\mathrm{Agree}(x)$ & Execution agreement (Eq.~\eqref{eq:result_agreement}). \\
$\mathrm{Consist}(x)$ & Clause consistency (Eq.~\eqref{eq:clause_consistency}). \\
$\mathrm{Verify}(x)$ & Validation score (Eq.~\eqref{eq:validation_score}). \\
$\mathrm{Struct}(x)$ & Structural score (Eq.~\eqref{eq:structural_score}). \\
$\lambda$ & Weight of the execution agreement (Eq.~\eqref{eq:sqlconsensus_confidence}). \\
$\widehat{c}(x)$ & \ours{} confidence (Eq.~\eqref{eq:sqlconsensus_confidence}). \\
\bottomrule
\end{tabular}
\end{table}

\subsection{Clause Forms and Execution Agreement}
\label{sec:clause_forms}

An SQL query consists of clauses, each of which specifies one part of its operation, such as the output columns in \texttt{SELECT}, the tables in \texttt{FROM}, the condition on rows in \texttt{WHERE}, or the grouping of rows in \texttt{GROUP BY}. A clause-level mapping $\sigma$ represents each SQL query by the normalized form of each of its clauses, derived from its abstract syntax tree (AST). A clause $\ell$ refers to a clause type such as \texttt{WHERE}, and $\sigma_{\ell}(y)$, the form of clause $\ell$ in $y$, is the normalized content of that clause, which is empty when $y$ does not contain $\ell$. The set of clauses that appear in any query of $\mathbf{Y}_{x}$ is denoted by $\mathcal{L}_{x}$. Equality of clause forms does not imply semantic equivalence between SQL queries.

Executing each generated query $y_i$ on $\mathcal{D}$ returns the result $r_i$, and this step does not use the reference SQL. The generated queries that reproduce the result of the primary prediction are referred to as execution-agreeing queries, and their indices form the agreement set

\begin{equation}
    \mathcal{A}_{x}=\{\,i\in\{1,\ldots,N\}:\hat{r}\neq\varnothing,\ r_i=\hat{r}\,\},
    \label{eq:result_agreement_set}
\end{equation}

where results are compared as sets of rows, without regard to order or duplicates, since the queries are checked against each other rather than against the reference SQL. A query whose execution fails or exceeds the time limit has no result, so the index of such a generated query is not in $\mathcal{A}_{x}$. A primary prediction whose execution returns no rows or produces no result has an empty agreement set, since many incorrect queries do so and matching on a result without rows carries little evidence. The execution agreement is defined as the share of generated queries in $\mathcal{A}_{x}$,

\begin{equation}
    \mathrm{Agree}(x)=\frac{|\mathcal{A}_{x}|}{N},
    \label{eq:result_agreement}
\end{equation}

which serves as one signal of \ours{}. With $N$ generated queries, $\mathrm{Agree}(x)$ takes at most $N+1$ distinct values, so many predictions are tied. Moreover, identical results do not imply that the queries compute them in the same way, since queries with different conditions or aggregations can return the same rows on the stored data. For example, the conditions \texttt{year = 2020} and \texttt{year >= 2020} coincide when the database contains no later year. Section~\ref{sec:sqlconsensus_representation} computes the clause forms, Section~\ref{sec:sqlconsensus_consistency} defines the clause consistency that separates such predictions, and Sections~\ref{sec:sqlconsensus_validation} and~\ref{sec:sqlconsensus_final} define the validation score of $\hat{y}$ and the confidence function.

\subsection{Clause Normalization}
\label{sec:sqlconsensus_representation}

Clause normalization computes the clause forms $\sigma_\ell(y)$ of Section~\ref{sec:clause_forms}, so that queries that differ only in their text, such as in aliases, formatting, or the order of terms, have the same clause forms. A query is parsed in the SQLite dialect with \texttt{sqlglot}~\citep{mao2023sqlglot} into its AST, a tree whose nodes are its clauses, expressions, and references to tables and columns, independently of whitespace and formatting. The mapping $\sigma$ assigns to each clause type $\ell$ the sorted tuple of expressions associated with it. The clause types cover the output (\texttt{SELECT}, \texttt{DISTINCT}), the tables and how they are joined (\texttt{FROM}, \texttt{JOIN}, \texttt{ON}), the conditions on rows and on groups of rows (\texttt{WHERE}, \texttt{HAVING}), the grouping, ordering, and truncation of rows (\texttt{GROUP}, \texttt{ORDER}, \texttt{LIMIT}), and the combination of queries by a set operation such as \texttt{UNION} (\texttt{SET}). The expressions of a clause type are collected from the outer query and from all queries embedded in it.

A table alias is a short name that a query gives to a table, such as \texttt{s} in \texttt{SELECT s.name FROM singer AS s}, and an output column alias is a name given to a column of the result. Normalization resolves table aliases to the tables they refer to, removes output column aliases, and normalizes identifier case and formatting. It also sorts commutative Boolean terms and normalizes the operand order of the symmetric predicates \texttt{=} and \texttt{<>}, so that \texttt{A AND B} and \texttt{B AND A}, or \texttt{a = b} and \texttt{b = a}, have the same form. The clause forms of the query above therefore do not depend on the choice of alias, whereas replacing \texttt{s.name} with \texttt{COUNT(*)} changes the form of the \texttt{SELECT} clause. A column can be written with its table, as in \texttt{singer.name}, or without it, as in \texttt{name}. A column written without its table is assigned to a table when only one table appears in the \texttt{FROM} and \texttt{JOIN} clauses of its query, or when the other queries for the same question attribute the column to exactly one of these tables. Since an absent clause has an empty form, a clause present in only one of two compared queries counts as a difference. A query that cannot be parsed is represented by its normalized string as a single clause.

\subsection{Clause Consistency}
\label{sec:sqlconsensus_consistency}

The clause consistency describes how the generated queries are spread over the forms of each clause. Only execution-agreeing queries contribute their clause forms, since they reach the same answer as $\hat{y}$, whereas a clause shared with a query of another result may reflect either a correct clause or a common mistake. For clause $\ell$ and generated query $y_i$, the variant $v_{i\ell}$ is $\sigma_\ell(y_i)$ when $i\in\mathcal{A}_{x}$. A generated query outside $\mathcal{A}_{x}$ is assigned a variant of its own regardless of its clauses, so it shares no form with another query and its different result counts as a distinct form of every clause. The share of generated queries with variant $v$ is $p_\ell(v)=|\{i:v_{i\ell}=v\}|/N$, and the clause consistency is one minus the largest normalized entropy over the clauses,

\begin{equation}
    \mathrm{Consist}(x)=1-\max_{\ell\in\mathcal{L}_{x}}\left(-\frac{1}{\log N}\sum_{v}p_\ell(v)\log p_\ell(v)\right).
    \label{eq:clause_consistency}
\end{equation}

The clause consistency equals one when all generated queries are execution-agreeing and share one form of every clause, and it equals zero when some clause takes a different form in every generated query. When $\mathcal{L}_{x}$ is empty, it is one. Predictions with the same $\mathrm{Agree}(x)$ are thereby separated by whether their execution-agreeing queries share one form of every clause or spread over several forms of some clause.

\subsection{Validation Score}
\label{sec:sqlconsensus_validation}

The validation score provides the clause-level verification of $\hat{y}$, as the probability with which the model judges $\hat{y}$ to be correct after checking its clauses against the question. Execution-agreeing queries that share their clause forms can still be incorrect in the same way, so this judgment examines $\hat{y}$ itself rather than its agreement with other queries. Given the question, the schema, the evidence, and $\hat{y}$, the clause-check prompt asks the model for a \texttt{Yes} or \texttt{No} answer (Table~\ref{tab:prompt_clause}). The quantities $h^{\mathrm{yes}}$ and $h^{\mathrm{no}}$ denote the next-token log-probabilities of the single-token responses \texttt{Yes} and \texttt{No}, and the validation score normalizes them over the two responses~\citep{ptrue2022language},

\begin{equation}
    \mathrm{Verify}(x)=\frac{\exp(h^{\mathrm{yes}})}{\exp(h^{\mathrm{yes}})+\exp(h^{\mathrm{no}})}.
    \label{eq:validation_score}
\end{equation}

\subsection{Confidence Function}
\label{sec:sqlconsensus_final}

All three signals lie in $[0,1]$. The structural score is defined as the average of the clause consistency and the validation score,

\begin{equation}
    \mathrm{Struct}(x)=\frac{\mathrm{Consist}(x)+\mathrm{Verify}(x)}{2},
    \label{eq:structural_score}
\end{equation}

and \ours{} combines it with the execution agreement,

\begin{equation}
    \widehat{c}(x)=\lambda\,\mathrm{Agree}(x)+(1-\lambda)\,\mathrm{Struct}(x),
    \label{eq:sqlconsensus_confidence}
\end{equation}

where $\lambda\in[0,1]$ weighs execution against structure. Predictions with the same $\mathrm{Agree}(x)$ are ordered by $\mathrm{Struct}(x)$. A step of $1/N$ in $\mathrm{Agree}(x)$ changes $\widehat{c}(x)$ by $\lambda/N$, whereas $\mathrm{Struct}(x)$ can change $\widehat{c}(x)$ by up to $1-\lambda$, so a prediction whose clause forms and validation give stronger support can also rank above a prediction with a higher $\mathrm{Agree}(x)$. When $\mathcal{A}_{x}$ is empty and $\mathcal{L}_{x}$ is not, the clause consistency is zero and $\widehat{c}(x)=(1-\lambda)\,\mathrm{Verify}(x)/2$. When all generated queries are execution-agreeing, $\widehat{c}(x)$ is at least $\lambda$.

Consider predictions $\hat{y}$ and $\hat{y}'$ for inputs $x$ and $x'$ with $N=5$. For each, four generated queries return the same result as the prediction and one produces a different one, so both have an execution agreement of $0.8$. For $\hat{y}'$, the four execution-agreeing queries share every clause form of the prediction. For $\hat{y}$, one of them uses a different \texttt{WHERE} condition, such as \texttt{year >= 2020} instead of \texttt{year = 2020}. The \texttt{WHERE} clause of $\hat{y}$ then takes three variants with shares $0.6$, $0.2$, and $0.2$, so its clause consistency is $0.41$, whereas each clause of $\hat{y}'$ has two variants with shares $0.8$ and $0.2$, so that of $\hat{y}'$ is $0.69$. With a validation score of $0.90$ for both, the structural score is $0.65$ for $\hat{y}$ and $0.79$ for $\hat{y}'$, and the confidence is $0.74$ and $0.80$ by Eq.~\eqref{eq:sqlconsensus_confidence}. $\mathrm{Agree}(x)$ alone does not separate the two predictions, but the clause consistency ranks $\hat{y}$ below $\hat{y}'$.
\subsection{Algorithm}
\label{sec:sqlconsensus_algorithm}

Algorithm~\ref{alg:sqlconsensus} summarizes the procedure for one input. Beyond the $N$ generated queries, \ours{} requires $N+1$ executions on $\mathcal{D}$ and one validation prompt for $\hat{y}$, and it generates no further text. In a deployed system, the confidence threshold that decides which predictions are returned directly can be set from the risk at each coverage on questions with known answers.

\begin{algorithm}[t]
\caption{\ours{} confidence estimation}
\label{alg:sqlconsensus}
\begin{algorithmic}[1]
\Require Input $x$, primary prediction $\hat{y}$, generated queries $y_1,\ldots,y_N$, database $\mathcal{D}$
\Ensure Confidence $\widehat{c}(x)$
\State Execute $\hat{y}$ and $y_1,\ldots,y_N$ on $\mathcal{D}$ to obtain $\hat{r}$ and $r_1,\ldots,r_N$
\State $\mathcal{A}_{x}\gets\{i:\hat{r}\neq\varnothing,\ r_i=\hat{r}\}$ and $\mathrm{Agree}(x)\gets|\mathcal{A}_{x}|/N$
\State Compute $\sigma(\hat{y})$ and $\sigma(y_1),\ldots,\sigma(y_N)$, using $\hat{y}$ and the generated queries to assign tables to columns written without them
\State Compute $\mathrm{Consist}(x)$ by Eq.~\eqref{eq:clause_consistency}
\State Compute $\mathrm{Verify}(x)$ by Eq.~\eqref{eq:validation_score} and $\mathrm{Struct}(x)$ by Eq.~\eqref{eq:structural_score}
\State \Return $\widehat{c}(x)$ by Eq.~\eqref{eq:sqlconsensus_confidence}
\end{algorithmic}
\end{algorithm}

\section{Experiments}
\label{sec:experiments}

\subsection{Datasets}
\label{sec:datasets}
We use BIRD and Spider as general-domain Text-to-SQL benchmarks~\citep{li2023bird, yu2018spider}. We additionally use EHRSQL~\citep{lee2022ehrsql}, which contains questions about hospital records in the MIMIC-III~\citep{johnson2016mimic} and eICU~\citep{pollard2018eicu} databases, and evaluate on all test questions of the two databases. All three benchmarks pair questions with SQLite databases.

\subsection{Experimental Setup}
\label{sec:experimental_setup}

\paragraph{Models and Settings}
We evaluate GPT-6-Luna~\citep{openai2026gpt6} and three open-weight models, Llama-3.1-8B-Instruct~\citep{grattafiori2024llama}, Qwen2.5-Coder-7B-Instruct~\citep{hui2024qwen2}, and Phi-4 (14B)~\citep{abdin2024phi}. Each model receives the natural-language question, the database schema, and, on BIRD, the evidence that the benchmark provides. On EHRSQL, the schema follows the OmniSQL preprocessing, which adds sampled and question-related column values to the table definitions~\citep{li2025omnisql}. The open-weight models reason before the final query, whereas GPT-6-Luna answers without reasoning, the only setting in which its API returns token probabilities. The primary prediction $\hat{y}$ is generated by greedy decoding. \ours{} uses $N=5$ generated queries sampled with temperature $\tau=1.0$ and nucleus sampling~\citep{holtzman2019curious} threshold $\rho=0.95$. The weight $\lambda$ in Eq.~\eqref{eq:sqlconsensus_confidence} is $0.60$, the value with the highest mean AUROC on 100 labeled training questions per benchmark that do not overlap the test questions, and it is shared by all models and benchmarks. Each query is executed on the SQLite database of its question with a time limit of 5 seconds. Tables~\ref{tab:prompt_open} and~\ref{tab:prompt_gpt} give the SQL generation prompts of the open-weight models and of GPT-6-Luna. Each prompt is sent as a single user message, with \ph{dialect}, \ph{schema}, \ph{evidence}, and \ph{question} replaced by the database engine, the schema, the evidence, and the question. The validation score of \ours{} uses the clause-check prompt in Table~\ref{tab:prompt_clause}, where \ph{candidate\_sql} is replaced with $\hat{y}$ and \ph{clauses} with the list of its clauses.

\begin{table}[t]
\centering
\caption{SQL generation prompt for the open-weight models.}
\label{tab:prompt_open}
\renewcommand{\baselinestretch}{1}\small
\begin{tabular}{>{\raggedright\arraybackslash}p{\dimexpr\textwidth-2\tabcolsep\relax}}
\toprule
\textbf{Open-Weight Models} \\
\midrule
You are a helpful SQL expert assistant. The assistant first thinks about how to write the SQL query by analyzing the question, database schema and external knowledge, then provides the final SQL query.\newline
Output format (strictly required): 1.~Reasoning inside \texttt{<think> </think>} tags. 2.~SQL query inside \texttt{<answer> </answer>} tags, with the SQL itself in a \bq\texttt{sql} \bq{} code block.\newline
Required structure: \texttt{<think>} ...reasoning... \texttt{</think>} \texttt{<answer>} \bq\texttt{sql SELECT ...} \bq{} \texttt{</answer>}\newline
Database Engine: \ph{dialect} \quad Database Schema: \ph{schema} \quad External Knowledge: \ph{evidence} \quad Question: \ph{question} \\
\bottomrule
\end{tabular}
\end{table}

\begin{table}[t]
\centering
\caption{SQL generation prompt for GPT-6-Luna.}
\label{tab:prompt_gpt}
\renewcommand{\baselinestretch}{1}\small
\begin{tabular}{>{\raggedright\arraybackslash}p{\dimexpr\textwidth-2\tabcolsep\relax}}
\toprule
\textbf{GPT-6-Luna} \\
\midrule
You are a SQL expert. Write a SQL query that answers the question using the database schema and external knowledge provided. Return only the final SQL query in one complete \bq\texttt{sql} \bq{} code block. Do not include explanations or intermediate reasoning.\newline
Database Engine: \ph{dialect} \quad Database Schema: \ph{schema} \quad External Knowledge: \ph{evidence} \quad Question: \ph{question} \\
\bottomrule
\end{tabular}
\end{table}

\begin{table}[t]
\centering
\caption{Clause-check prompt for the validation score of \ours{}.}
\label{tab:prompt_clause}
\renewcommand{\baselinestretch}{1}\small
\begin{tabular}{>{\raggedright\arraybackslash}p{\dimexpr\textwidth-2\tabcolsep\relax}}
\toprule
\textbf{Clause Check} \\
\midrule
Below is a Text-to-SQL question, its database schema, and a candidate SQL answer with its clauses listed separately. Check each clause of the candidate against the question and the schema:\newline
- FROM/JOIN: the tables are the ones the question needs, and every join uses the correct key columns.\newline
- WHERE/HAVING: every condition stated in the question is present with the correct column, operator, and value, and no condition is added that the question does not state.\newline
- SELECT: the returned columns, aggregations, and DISTINCT match what the question asks for.\newline
- GROUP BY/ORDER BY/LIMIT: grouping, ordering, and row limits match the question.\newline
Output ``Yes'' only if every clause is correct; otherwise output ``No''. Only output ``Yes'' or ``No''.\newline
Question: \ph{question} \quad Database schema: \ph{schema} \quad Candidate SQL: \ph{candidate\_sql} \quad Clauses of the candidate SQL: \ph{clauses} \\
\bottomrule
\end{tabular}
\end{table}

\paragraph{Evaluation Metrics}
Correctness is determined by Eq.~\eqref{eq:execution_correctness}. Our primary criterion is discrimination, which we measure with AUROC~\citep{hanley1982meaning}, treating correct predictions as the positive class. To evaluate the usefulness of this ranking for selective prediction, both result tables additionally report risk at fixed coverage levels of 10\% and 20\%~\citep{geifman2017selective}. The $n$ evaluated examples are sorted in decreasing order of confidence, and $z_{(i)}\in\{0,1\}$ denotes the correctness of the $i$-th example in this order. For a retained fraction $q\in\{0.1,0.2\}$,

\begin{equation}
    k_q=\max\{1,\lceil q n\rceil\},\qquad
    R@q=\frac{1}{k_q}\sum_{i=1}^{k_q}(1-z_{(i)}).
    \label{eq:experimental_risk_coverage}
\end{equation}

R@10\% is therefore the error rate when a system returns only the 10\% most confident predictions directly and refers the remaining questions for review. Within an exact confidence tie, we average over uniformly random orderings. Each table also reports the average AUROC over its two benchmarks or databases, and AUROC and risk are expressed as percentages.

\subsection{Baselines}
\label{sec:baselines}

We compare \ours{} with ten confidence estimation baselines, described below. Execution Consistency, Schema Consistency, Averaged Consistency, Code-MUE, and DINCO use $N=5$ generated queries, and Semantic Entropy uses $N=10$.
\paragraph{P(True)}
P(True)~\citep{ptrue2022language} asks the model whether its prediction is correct with the prompt in Table~\ref{tab:prompt_ptrue} and uses the probability of Yes, normalized over Yes and No, as its confidence.

\begin{table}[t]
\centering
\caption{P(True) prompt.}
\label{tab:prompt_ptrue}
\renewcommand{\baselinestretch}{1}\small
\begin{tabular}{>{\raggedright\arraybackslash}p{\dimexpr\textwidth-2\tabcolsep\relax}}
\toprule
\textbf{P(True)} \\
\midrule
Below is a Text-to-SQL question, its database schema, and a candidate SQL answer. Determine whether the candidate SQL correctly answers the question. Only output ``Yes'' or ``No''.\newline
Question: \ph{question} \quad Database schema: \ph{schema} \quad Candidate SQL: \ph{candidate\_sql} \\
\bottomrule
\end{tabular}
\end{table}

\paragraph{Verbal Confidence}
Verbal Confidence~\citep{tian2023verbal} estimates confidence by prompting the model to report a numerical confidence in $[0,1]$ for its prediction. The instruction in Table~\ref{tab:prompt_verbal} is appended to the generation prompt.

\begin{table}[t]
\centering
\caption{Verbal Confidence instruction, appended to the SQL generation prompt.}
\label{tab:prompt_verbal}
\renewcommand{\baselinestretch}{1}\small
\begin{tabular}{>{\raggedright\arraybackslash}p{\dimexpr\textwidth-2\tabcolsep\relax}}
\toprule
\textbf{Verbal Confidence} \\
\midrule
After the final SQL code block, report the probability that your SQL query correctly answers the question. Output exactly one decimal number between 0 and 1 inside \texttt{<confidence>...</confidence>}. Do not put SQL or explanations inside the confidence tags. \\
\bottomrule
\end{tabular}
\end{table}

\paragraph{Semantic Entropy}
Semantic Entropy~\citep{farquhar2024semantic} groups generated queries by semantic equivalence using bidirectional entailment conditioned on the question and computes the entropy of the probability distribution over these groups.

\paragraph{MPS}
MPS~\citep{liu2025calibrating} performs post-hoc calibration using the recurrence frequencies of the sub-clauses of the prediction among generated queries and its sequence log-probability. A logistic regression fitted on 1,000 examples randomly sampled from the training set of each benchmark maps these features to a confidence score.

\paragraph{Execution Consistency}
Execution Consistency~\citep{maleki2026confidence} estimates confidence from execution results, as the fraction of generated queries whose results match that of the prediction.

\paragraph{Schema Consistency}
Schema Consistency~\citep{maleki2026confidence} groups generated queries according to the tables and columns they reference. The fraction of generated queries assigned to the group of the prediction provides its confidence score.

\paragraph{Averaged Consistency}
Averaged Consistency takes the mean of the Execution Consistency and Schema Consistency scores of the prediction. It serves as a plain combination of structure and execution against which the combination in \ours{} is compared.

\paragraph{SAC}
SQL-Aware Confidence (SAC)~\citep{maleki2026confidence} estimates confidence from the probabilities of SQL keywords, operators, and schema-linked tokens in the prediction, adding to each token the probability of alternative tokens that yield an equivalent query. The token scores are aggregated by their mean (SAC-Avg) or product (SAC-Prod).

\paragraph{DINCO}
DINCO~\citep{dinco2026calibrating} combines alternative answers generated by the model with their P(True) scores. It normalizes the score of the prediction by the scores of contradicting alternatives and averages the normalized score with the agreement rate between the prediction and the alternatives.

\paragraph{Code-MUE}
Code-MUE~\citep{ren2026code} estimates the uncertainty of generated code from the spectral entropy of the pairwise agreement in execution behavior among sampled programs. In Text-to-SQL, this entropy reduces to that of the execution groups of the generated queries.

\subsection{Main Results}
\label{sec:main_results}

\paragraph{Execution Accuracy}
Table~\ref{tab:execution_accuracy} reports the execution accuracy of the primary prediction $\hat{y}$ for each model.

\begin{table}[t]
\centering
\caption{Execution accuracy of the primary prediction $\hat{y}$ in percent.}
\label{tab:execution_accuracy}
\renewcommand{\baselinestretch}{1}\small
\setlength{\tabcolsep}{4pt}
\renewcommand{\arraystretch}{1.1}
\begin{tabular}{l cccc}
\toprule
\textbf{Model} & \textbf{BIRD} & \textbf{Spider} & \textbf{MIMIC-III} & \textbf{eICU} \\
\midrule
Llama-3.1-8B-Instruct & 37.73 & 62.04 & 9.91 & 14.45 \\
Qwen2.5-Coder-7B-Instruct & 51.50 & 78.39 & 13.72 & 10.10 \\
Phi-4 & 49.41 & 74.15 & 22.73 & 20.65 \\
GPT-6-Luna & 57.45 & 78.02 & 29.62 & 28.40 \\
\bottomrule
\end{tabular}
\end{table}

\paragraph{Discrimination Performance}
Tables~\ref{tab:main_results_auc_risk_by_model} and~\ref{tab:ehrsql_results_auc_risk_by_model} report the results on BIRD and Spider and on the MIMIC-III and eICU databases of EHRSQL. \ours{} achieves the highest AUROC in all sixteen settings. On BIRD and Spider, its margin over MPS ranges from 7.07 to 18.07 points. Execution Consistency is the strongest baseline in three of these settings, for Llama-3.1 on Spider, Qwen2.5-Coder on BIRD, and Phi-4 on Spider, where \ours{} exceeds it by 4.74 to 7.11 points. Averaged Consistency leads for Phi-4 on BIRD with 79.38\% against 83.85\% for \ours{}, and Code-MUE leads the baselines for Llama-3.1 on BIRD and Qwen2.5-Coder on Spider, with 81.46\% and 80.33\% against 90.29\% and 84.70\% for \ours{}. On EHRSQL, \ours{} exceeds the strongest baseline by 6.51 to 12.66 points, most for Qwen2.5-Coder on eICU with 86.85\% against 74.19\% for P(True). The combination of execution and clause signals thus ranks predictions above each kind of estimator on its own, Execution Consistency and Code-MUE for execution and MPS and Schema Consistency for structure. \ours{} also exceeds Averaged Consistency in all sixteen settings, by 4.47 to 29.12 points.

For GPT-6-Luna, \ours{} also has the highest AUROC on all four datasets. On BIRD and Spider, where Verbal Confidence is the strongest baseline, \ours{} reaches 77.58\% and 75.13\%, 6.54 and 0.28 points above it, and on MIMIC-III and eICU it exceeds Code-MUE and Execution Consistency by 8.00 and 6.51 points. Verbal Confidence, in contrast, stays between 51.55\% and 62.91\% for the three open-weight models.

\paragraph{Selective Prediction}
On BIRD and Spider, \ours{} achieves the lowest risk at 10\% coverage in seven of the eight settings and at 20\% in six. When the 10\% most confident predictions are accepted, the error rate of \ours{} is 7.14\% for Llama-3.1 on BIRD against 19.58\% for Execution Consistency. The two exceptions are Llama-3.1 on Spider, where MPS reaches 4.19\% and 4.65\% against 5.12\% and 6.51\% for \ours{} and P(True) equals MPS at 10\%, and GPT-6-Luna on Spider at 20\%, where Verbal Confidence is lowest. On EHRSQL, \ours{} has the lowest risk at both levels in seven of the eight settings, all but GPT-6-Luna on eICU, where SAC-Avg is lowest at 10\% and \ours{} at 20\%. The ranking thus carries over to the predictions that a system would return directly, with the lowest risk at 10\% coverage in fourteen of the sixteen settings.

\paragraph{Paired Bootstrap Comparison}
Table~\ref{tab:bootstrap} tests the AUROC margin of \ours{} over the strongest baseline of each setting with a paired bootstrap that resamples the questions 10,000 times and gives a two-sided $p$-value. The Holm procedure~\citep{holm1979simple} adjusts these values over the sixteen settings, and every $p$ reported below is the adjusted one. On BIRD and Spider, $p$ is below 0.001 in seven of the eight settings and is 0.84 for GPT-6-Luna on Spider, where the two AUROCs differ by 0.28 points. On EHRSQL, $p$ is at most 0.004 in all eight settings. The margin of \ours{} therefore exceeds what resampling the questions explains in the fifteen settings with $p$ below 0.05 in Table~\ref{tab:bootstrap}, while for GPT-6-Luna on Spider \ours{} still has the highest AUROC but its margin lies within the variation from resampling the questions.

\clearpage
\vspace*{\fill}
\begin{table}[H]
\centering
\renewcommand{\baselinestretch}{1}\normalsize
\caption{AUROC and selective risk on BIRD and Spider. Bold marks the best value for each model.}
\label{tab:main_results_auc_risk_by_model}
\vspace{4pt}
\setlength{\tabcolsep}{2.5pt}
\renewcommand{\arraystretch}{1.0}
\begin{adjustbox}{max totalsize={\linewidth}{0.88\textheight},center}
\begin{tabular}{l ccc ccc c}
\toprule
\multirow{2}{*}{\textbf{Method}}
& \multicolumn{3}{c}{\textbf{BIRD}}
& \multicolumn{3}{c}{\textbf{Spider}}
& \multirow{2}{*}{\shortstack{\textbf{Avg}\\AUROC~$\uparrow$}} \\
\cmidrule(lr){2-4}\cmidrule(lr){5-7}
& AUROC~$\uparrow$ & R@10\%~$\downarrow$ & R@20\%~$\downarrow$
  & AUROC~$\uparrow$ & R@10\%~$\downarrow$ & R@20\%~$\downarrow$ & \\
\midrule
\multicolumn{8}{l}{\textbf{Llama-3.1-8B-Instruct}} \\
P(True) & 68.20 & 32.03 & 35.39 & 71.48 & \textbf{4.19} & 6.12 & 69.84 \\
Verbal Confidence & 59.14 & 67.45 & 67.45 & 60.13 & 38.87 & 38.87 & 59.63 \\
Semantic Entropy & 66.85 & 35.16 & 38.76 & 66.82 & 13.10 & 17.15 & 66.83 \\
MPS & 72.22 & 22.73 & 29.64 & 76.09 & \textbf{4.19} & \textbf{4.65} & 74.15 \\
Execution Consistency & 78.96 & 19.58 & 22.11 & 82.71 & 10.59 & 10.59 & 80.83 \\
Schema Consistency & 68.39 & 27.04 & 34.38 & 71.22 & 15.43 & 15.43 & 69.81 \\
Averaged Consistency & 76.76 & 15.15 & 22.69 & 81.48 & 7.75 & 7.96 & 79.12 \\
SAC-Avg & 69.11 & 31.82 & 41.04 & 57.28 & 20.93 & 25.81 & 63.20 \\
SAC-Prod & 71.17 & 25.97 & 37.13 & 66.52 & 17.21 & 18.37 & 68.84 \\
DINCO & 69.32 & 30.72 & 36.11 & 72.97 & 7.44 & 7.67 & 71.14 \\
Code-MUE & 81.46 & 21.82 & 30.06 & 79.67 & 8.47 & 8.47 & 80.56 \\
\ours{} (Ours) & \textbf{90.29} & \textbf{7.14} & \textbf{12.38} & \textbf{87.88} & 5.12 & 6.51 & \textbf{89.08} \\
\midrule
\multicolumn{8}{l}{\textbf{Qwen2.5-Coder-7B-Instruct}} \\
P(True) & 68.06 & 22.08 & 22.80 & 72.11 & 5.58 & 4.42 & 70.08 \\
Verbal Confidence & 51.55 & 46.19 & 47.59 & 53.30 & 12.18 & 17.18 & 52.42 \\
Semantic Entropy & 73.71 & 17.95 & 19.91 & 69.35 & 6.30 & 6.56 & 71.53 \\
MPS & 75.29 & 14.94 & 18.57 & 77.63 & 3.72 & 3.72 & 76.46 \\
Execution Consistency & 82.76 & 17.81 & 17.81 & 80.05 & 9.12 & 9.12 & 81.40 \\
Schema Consistency & 72.64 & 26.85 & 26.85 & 67.15 & 14.40 & 14.40 & 69.90 \\
Averaged Consistency & 82.08 & 14.33 & 14.33 & 78.42 & 8.59 & 8.59 & 80.25 \\
SAC-Avg & 71.34 & 21.57 & 26.47 & 66.82 & 10.23 & 10.93 & 69.08 \\
SAC-Prod & 72.07 & 20.92 & 26.14 & 69.95 & 7.44 & 8.60 & 71.01 \\
DINCO & 68.96 & 15.58 & 19.22 & 69.57 & 3.26 & 6.74 & 69.27 \\
Code-MUE & 80.56 & 19.44 & 19.44 & 80.33 & 7.68 & 7.68 & 80.45 \\
\ours{} (Ours) & \textbf{87.50} & \textbf{6.49} & \textbf{6.84} & \textbf{84.70} & \textbf{2.33} & \textbf{2.33} & \textbf{86.10} \\
\midrule
\multicolumn{8}{l}{\textbf{Phi-4}} \\
P(True) & 63.45 & 28.57 & 32.57 & 69.04 & 5.58 & 7.44 & 66.25 \\
Verbal Confidence & 55.45 & 31.38 & 40.88 & 62.91 & 16.15 & 16.15 & 59.18 \\
Semantic Entropy & 65.92 & 25.32 & 30.94 & 65.39 & 9.32 & 10.04 & 65.65 \\
MPS & 72.67 & 20.13 & 22.15 & 71.70 & 5.58 & 6.99 & 72.19 \\
Execution Consistency & 78.86 & 25.40 & 25.40 & 72.18 & 15.91 & 15.91 & 75.52 \\
Schema Consistency & 70.21 & 34.89 & 34.89 & 61.52 & 21.37 & 21.37 & 65.87 \\
Averaged Consistency & 79.38 & 20.79 & 20.79 & 71.06 & 15.22 & 15.22 & 75.22 \\
SAC-Avg & 59.98 & 41.83 & 37.05 & 57.97 & 13.95 & 15.58 & 58.97 \\
SAC-Prod & 63.31 & 38.56 & 36.39 & 62.11 & 14.42 & 14.65 & 62.71 \\
DINCO & 64.95 & 24.68 & 32.25 & 65.86 & 6.51 & 12.33 & 65.41 \\
Code-MUE & 77.02 & 26.56 & 26.56 & 71.79 & 15.50 & 15.50 & 74.40 \\
\ours{} (Ours) & \textbf{83.85} & \textbf{9.74} & \textbf{14.33} & \textbf{79.29} & \textbf{2.79} & \textbf{4.88} & \textbf{81.57} \\
\midrule
\multicolumn{8}{l}{\textbf{GPT-6-Luna}} \\
P(True) & 66.49 & 15.69 & 19.61 & 65.81 & 6.05 & 8.60 & 66.15 \\
Verbal Confidence & 71.04 & 20.70 & 21.88 & 74.85 & 2.10 & \textbf{2.13} & 72.95 \\
Semantic Entropy & 60.55 & 33.06 & 33.06 & 60.77 & 16.79 & 16.79 & 60.66 \\
MPS & 66.60 & 22.22 & 23.86 & 66.66 & 5.58 & 8.14 & 66.63 \\
Execution Consistency & 64.73 & 33.85 & 33.85 & 60.54 & 18.03 & 18.03 & 62.63 \\
Schema Consistency & 58.73 & 37.60 & 37.60 & 56.06 & 19.68 & 19.68 & 57.40 \\
Averaged Consistency & 65.65 & 32.66 & 32.66 & 61.36 & 17.56 & 17.56 & 63.51 \\
SAC-Avg & 65.01 & 21.57 & 20.92 & 58.38 & 8.84 & 12.33 & 61.69 \\
SAC-Prod & 66.63 & 18.30 & 20.59 & 61.43 & 8.37 & 9.53 & 64.03 \\
DINCO & 63.87 & 18.42 & 24.01 & 53.70 & 13.95 & 17.48 & 58.78 \\
Code-MUE & 64.50 & 33.81 & 33.81 & 61.67 & 17.52 & 17.52 & 63.09 \\
\ours{} (Ours) & \textbf{77.58} & \textbf{9.80} & \textbf{13.40} & \textbf{75.13} & \textbf{0.47} & 3.72 & \textbf{76.35} \\
\bottomrule
\end{tabular}
\end{adjustbox}
\end{table}
\vspace*{\fill}
\clearpage

\clearpage
\vspace*{\fill}
\begin{table}[H]
\centering
\renewcommand{\baselinestretch}{1}\normalsize
\caption{AUROC and selective risk on MIMIC-III and eICU in EHRSQL. Bold marks the best value for each model.}
\label{tab:ehrsql_results_auc_risk_by_model}
\vspace{4pt}
\setlength{\tabcolsep}{2.5pt}
\renewcommand{\arraystretch}{1.0}
\begin{adjustbox}{max totalsize={\linewidth}{0.88\textheight},center}
\begin{tabular}{l ccc ccc c}
\toprule
\multirow{2}{*}{\textbf{Method}}
& \multicolumn{3}{c}{\textbf{MIMIC-III}}
& \multicolumn{3}{c}{\textbf{eICU}}
& \multirow{2}{*}{\shortstack{\textbf{Avg}\\AUROC~$\uparrow$}} \\
\cmidrule(lr){2-4}\cmidrule(lr){5-7}
& AUROC~$\uparrow$ & R@10\%~$\downarrow$ & R@20\%~$\downarrow$
  & AUROC~$\uparrow$ & R@10\%~$\downarrow$ & R@20\%~$\downarrow$ & \\
\midrule
\multicolumn{8}{l}{\textbf{Llama-3.1-8B-Instruct}} \\
P(True) & 68.85 & 72.63 & 78.09 & 62.64 & 79.44 & 78.25 & 65.74 \\
Verbal Confidence & 70.50 & 84.36 & 84.36 & 64.79 & 79.75 & 79.75 & 67.65 \\
Semantic Entropy & 58.74 & 86.03 & 84.19 & 64.28 & 72.42 & 75.11 & 61.51 \\
MPS & 75.92 & 73.18 & 71.51 & 71.05 & 71.67 & 70.47 & 73.48 \\
Execution Consistency & 60.41 & 72.60 & 82.40 & 60.32 & 72.59 & 75.49 & 60.37 \\
Schema Consistency & 46.61 & 85.47 & 92.74 & 58.03 & 76.82 & 79.67 & 52.32 \\
Averaged Consistency & 55.21 & 79.70 & 88.63 & 60.09 & 72.46 & 81.68 & 57.65 \\
SAC-Avg & 58.33 & 85.47 & 87.15 & 54.25 & 87.78 & 86.07 & 56.29 \\
SAC-Prod & 63.09 & 82.68 & 86.87 & 53.74 & 85.00 & 87.47 & 58.41 \\
DINCO & 65.61 & 72.31 & 76.82 & 60.05 & 78.33 & 80.45 & 62.83 \\
Code-MUE & 76.26 & 75.25 & 81.82 & 73.00 & 75.00 & 78.16 & 74.63 \\
\ours{} (Ours) & \textbf{84.33} & \textbf{55.31} & \textbf{62.29} & \textbf{81.30} & \textbf{51.11} & \textbf{58.50} & \textbf{82.82} \\
\midrule
\multicolumn{8}{l}{\textbf{Qwen2.5-Coder-7B-Instruct}} \\
P(True) & 75.23 & 68.16 & 66.76 & 74.19 & 73.33 & 75.49 & 74.71 \\
Verbal Confidence & 60.31 & 82.53 & 82.90 & 61.97 & 85.75 & 85.83 & 61.14 \\
Semantic Entropy & 66.74 & 66.50 & 74.31 & 62.84 & 78.64 & 81.70 & 64.79 \\
MPS & 77.94 & 60.34 & 65.64 & 72.35 & 70.56 & 69.92 & 75.14 \\
Execution Consistency & 65.78 & 59.25 & 68.25 & 60.22 & 64.26 & 74.44 & 63.00 \\
Schema Consistency & 59.79 & 65.20 & 70.53 & 57.68 & 74.74 & 76.94 & 58.74 \\
Averaged Consistency & 65.80 & 61.45 & 69.01 & 62.67 & 68.01 & 74.09 & 64.23 \\
SAC-Avg & 65.92 & 72.07 & 75.98 & 67.40 & 75.00 & 81.06 & 66.66 \\
SAC-Prod & 66.24 & 72.63 & 74.30 & 64.27 & 76.11 & 81.34 & 65.25 \\
DINCO & 72.01 & 60.34 & 66.48 & 66.39 & 69.44 & 74.93 & 69.20 \\
Code-MUE & 74.59 & 60.85 & 69.54 & 72.54 & 65.99 & 74.35 & 73.57 \\
\ours{} (Ours) & \textbf{86.05} & \textbf{42.46} & \textbf{53.91} & \textbf{86.85} & \textbf{50.56} & \textbf{62.40} & \textbf{86.45} \\
\midrule
\multicolumn{8}{l}{\textbf{Phi-4}} \\
P(True) & 70.04 & 49.16 & 56.42 & 70.68 & 57.78 & 62.95 & 70.36 \\
Verbal Confidence & 63.86 & 63.90 & 68.61 & 65.45 & 61.27 & 67.64 & 64.66 \\
Semantic Entropy & 61.56 & 62.43 & 66.75 & 56.01 & 71.67 & 74.53 & 58.78 \\
MPS & 71.69 & 43.58 & 50.56 & 67.10 & 56.67 & 65.89 & 69.39 \\
Execution Consistency & 73.80 & 49.19 & 55.08 & 71.23 & 55.19 & 57.92 & 72.51 \\
Schema Consistency & 65.80 & 57.14 & 59.39 & 65.49 & 66.99 & 66.99 & 65.65 \\
Averaged Consistency & 74.66 & 45.18 & 53.41 & 72.23 & 50.74 & 58.10 & 73.44 \\
SAC-Avg & 64.72 & 62.57 & 65.36 & 63.75 & 68.89 & 65.74 & 64.23 \\
SAC-Prod & 58.31 & 62.01 & 65.64 & 55.14 & 68.89 & 66.30 & 56.72 \\
DINCO & 59.37 & 48.04 & 62.85 & 56.79 & 66.11 & 66.57 & 58.08 \\
Code-MUE & 75.51 & 49.58 & 57.29 & 71.54 & 54.88 & 58.69 & 73.53 \\
\ours{} (Ours) & \textbf{84.25} & \textbf{32.96} & \textbf{37.43} & \textbf{82.73} & \textbf{46.67} & \textbf{46.24} & \textbf{83.49} \\
\midrule
\multicolumn{8}{l}{\textbf{GPT-6-Luna}} \\
P(True) & 70.65 & 40.22 & 45.25 & 65.85 & 46.11 & 52.37 & 68.25 \\
Verbal Confidence & 68.13 & 65.02 & 55.79 & 65.97 & 78.12 & 61.15 & 67.05 \\
Semantic Entropy & 61.74 & 49.07 & 52.46 & 61.80 & 55.30 & 57.74 & 61.77 \\
MPS & 69.22 & 37.43 & 47.49 & 60.78 & 62.22 & 61.28 & 65.00 \\
Execution Consistency & 71.32 & 55.25 & 55.25 & 70.93 & 56.66 & 56.66 & 71.12 \\
Schema Consistency & 62.37 & 61.64 & 61.64 & 60.77 & 63.83 & 63.83 & 61.57 \\
Averaged Consistency & 70.76 & 53.97 & 53.97 & 69.62 & 55.73 & 55.73 & 70.19 \\
SAC-Avg & 65.71 & 44.69 & 48.04 & 66.59 & \textbf{39.44} & 50.42 & 66.15 \\
SAC-Prod & 64.17 & 49.16 & 49.72 & 64.35 & 42.78 & 52.09 & 64.26 \\
DINCO & 62.62 & 52.79 & 57.26 & 59.99 & 52.78 & 57.38 & 61.31 \\
Code-MUE & 71.35 & 54.56 & 54.56 & 69.08 & 57.04 & 57.04 & 70.21 \\
\ours{} (Ours) & \textbf{79.35} & \textbf{31.84} & \textbf{39.11} & \textbf{77.44} & 45.00 & \textbf{48.19} & \textbf{78.40} \\
\bottomrule
\end{tabular}
\end{adjustbox}
\end{table}

\begin{table}[t]
\centering
\caption{AUROC margin of \ours{} over the strongest baseline ($\Delta$) and its Holm-adjusted paired-bootstrap $p$-value.}
\label{tab:bootstrap}
\vspace{4pt}
\renewcommand{\baselinestretch}{1}\small
\setlength{\tabcolsep}{4pt}
\renewcommand{\arraystretch}{1.1}
\begin{adjustbox}{max width=\linewidth}
\begin{tabular}{l cc cc cc cc}
\toprule
\multirow{2}{*}{\textbf{Model}} & \multicolumn{2}{c}{\textbf{BIRD}} & \multicolumn{2}{c}{\textbf{Spider}} & \multicolumn{2}{c}{\textbf{MIMIC-III}} & \multicolumn{2}{c}{\textbf{eICU}} \\
\cmidrule(lr){2-3}\cmidrule(lr){4-5}\cmidrule(lr){6-7}\cmidrule(lr){8-9}
& $\Delta$ & $p$ & $\Delta$ & $p$ & $\Delta$ & $p$ & $\Delta$ & $p$ \\
\midrule
Llama-3.1 & 8.83 & $<$0.001 & 5.17 & $<$0.001 & 8.07 & 0.004 & 8.30 & 0.001 \\
Qwen2.5-Coder & 4.74 & $<$0.001 & 4.37 & $<$0.001 & 8.11 & $<$0.001 & 12.66 & $<$0.001 \\
Phi-4 & 4.47 & $<$0.001 & 7.11 & $<$0.001 & 8.74 & $<$0.001 & 10.50 & $<$0.001 \\
GPT-6-Luna & 6.54 & $<$0.001 & 0.28 & 0.835 & 8.00 & $<$0.001 & 6.51 & $<$0.001 \\
\bottomrule
\end{tabular}
\end{adjustbox}
\end{table}
\vspace*{\fill}

\subsection{Sampling Budget Results}
\label{sec:sampling_budget_results}

\begin{figure*}[tp]
\centering
\includegraphics[width=0.85\textwidth]{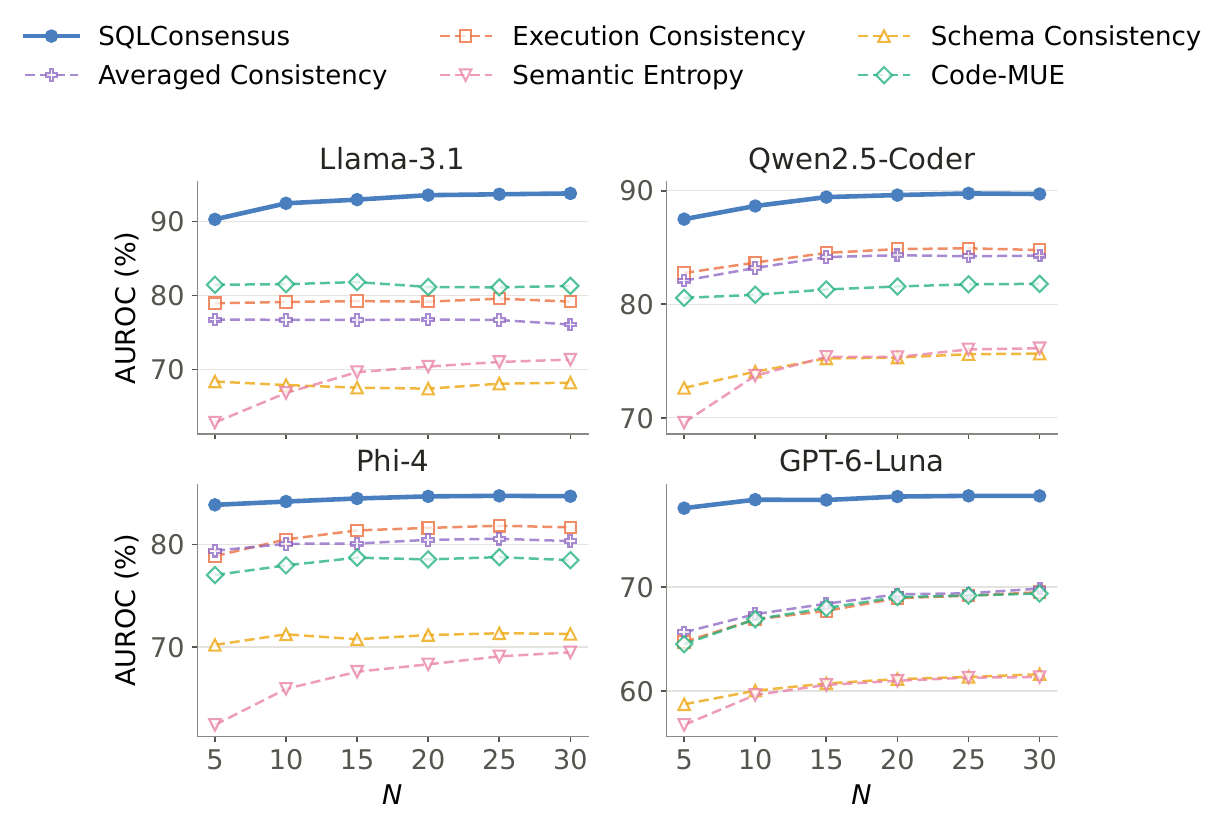}
\caption{AUROC on BIRD across sampling budgets.}
\label{fig:sampling_budget_bird}
\end{figure*}

\begin{figure*}[tp]
\centering
\includegraphics[width=0.85\textwidth]{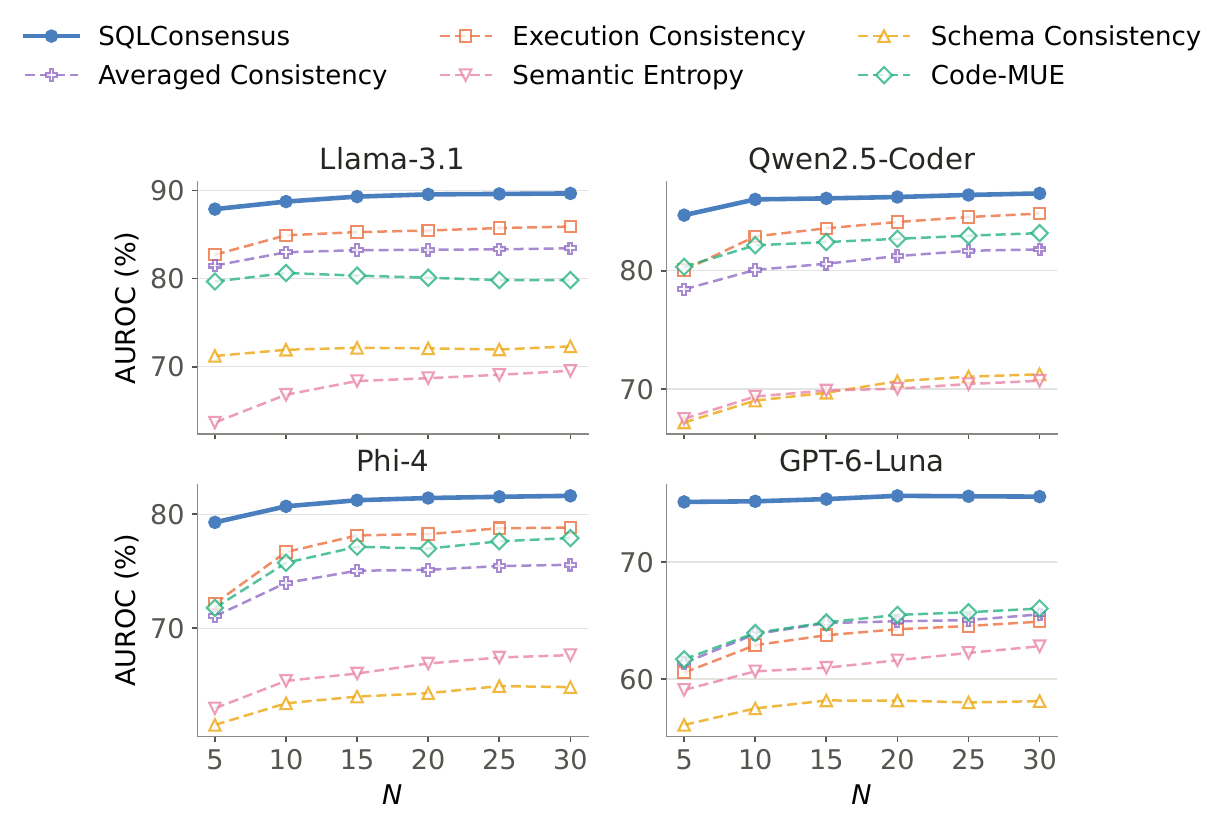}
\caption{AUROC on Spider across sampling budgets.}
\label{fig:sampling_budget_spider}
\end{figure*}

\begin{figure*}[tp]
\centering
\includegraphics[width=0.85\textwidth]{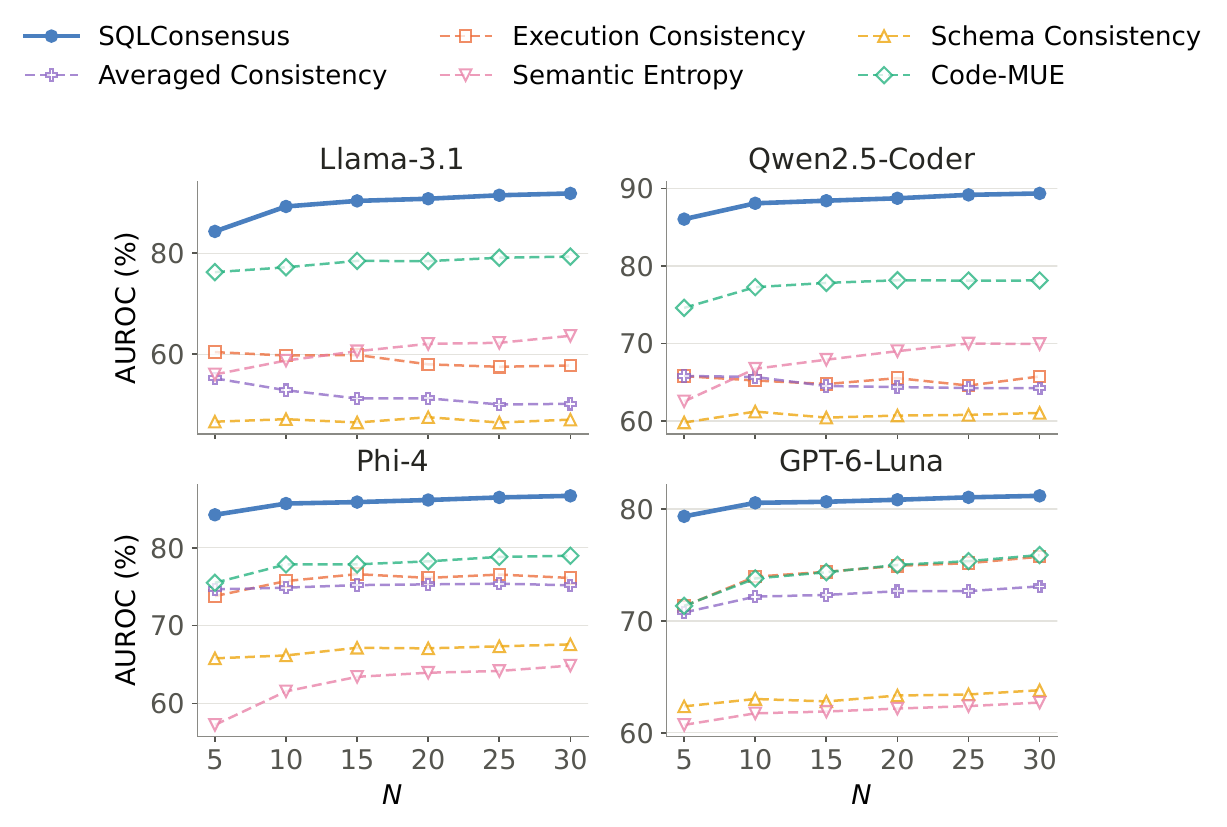}
\caption{AUROC on MIMIC-III in EHRSQL across sampling budgets.}
\label{fig:sampling_budget_mimic}
\end{figure*}

\begin{figure*}[tp]
\centering
\includegraphics[width=0.85\textwidth]{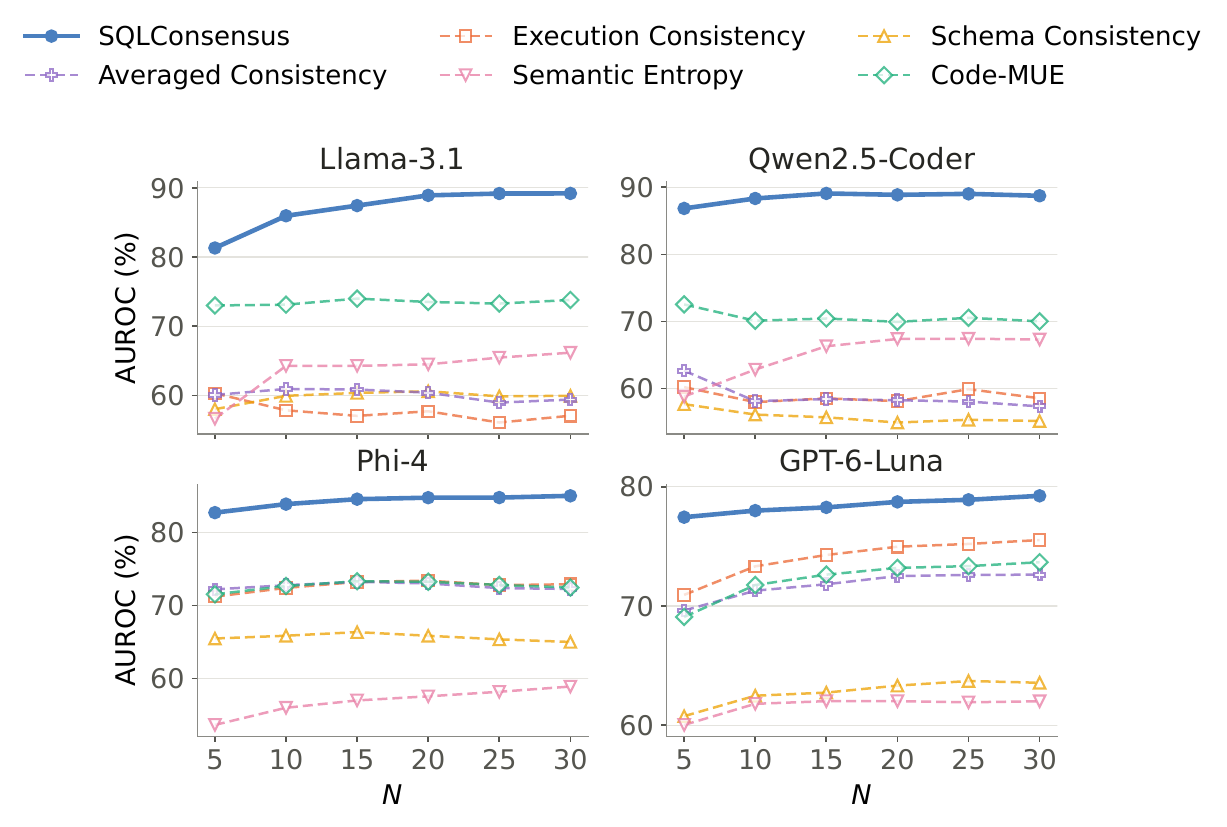}
\caption{AUROC on eICU in EHRSQL across sampling budgets.}
\label{fig:sampling_budget_eicu}
\end{figure*}

Figures~\ref{fig:sampling_budget_bird} and~\ref{fig:sampling_budget_spider} show on BIRD and Spider the AUROC of \ours{}, Execution Consistency, Schema Consistency, Averaged Consistency, Code-MUE, and Semantic Entropy as the number of generated queries increases from $N=5$ to $N=30$. Smaller budgets use the first $N$ generated queries of the same recorded pool, so that all budgets share the same predictions. For all four models, \ours{} ranks first at every $N$ on both benchmarks. Its AUROC increases by at most 3.50 points from $N=5$ to $N=30$, for Llama-3.1 on BIRD from 90.29\% to 93.79\%, and by less than one point beyond $N=15$ in all eight settings. The baselines depend more on the budget, with gains of up to 8.50 for Semantic Entropy in the same setting, from 62.85\% to 71.35\%. Except for Qwen2.5-Coder on Spider, where Execution Consistency at $N=30$ is 0.13 points higher, \ours{} at $N=5$ nevertheless exceeds every baseline at $N=30$.
On EHRSQL, shown in Figures~\ref{fig:sampling_budget_mimic} and~\ref{fig:sampling_budget_eicu}, \ours{} ranks first at every $N$ in all eight settings. Its AUROC rises more with the budget than on BIRD and Spider, by up to 7.87 points for Llama-3.1 on eICU, from 81.30\% to 89.17\%, and by 7.53 points for the same model on MIMIC-III. \ours{} also stays above Averaged Consistency at every $N$ in all sixteen settings.

\section{Analysis}
\label{sec:analysis}
This section examines where the ranking of \ours{} comes from and how far it extends. The component analysis, the restriction to execution-agreeing queries, and the online ranking of the structural scores isolate the contribution of each signal and of the design choices. The confidence distributions and the discrimination across query characteristics show how the confidence separates correct from incorrect predictions, and the latency analysis relates the ranking to the cost of the estimate.

\begin{table*}[tp]
\centering
\caption{AUROC of \ours{} and its change in points when one signal is removed.}
\label{tab:component_ablation}
\vspace{4pt}
\renewcommand{\baselinestretch}{1}\small
\setlength{\tabcolsep}{5pt}
\renewcommand{\arraystretch}{1.1}
\begin{adjustbox}{max width=\textwidth}
\begin{tabular}{l lllll}
\toprule
\textbf{Method} & \textbf{BIRD} & \textbf{Spider} & \textbf{MIMIC-III} & \textbf{eICU} & \textbf{Avg} \\
\midrule
\multicolumn{6}{l}{\textbf{Llama-3.1-8B-Instruct}} \\
\ours{} & \textbf{90.29} & \textbf{87.88} & \textbf{84.33} & \textbf{81.30} & \textbf{85.95} \\
\quad w/o Agree & 81.44 {\scriptsize($-8.85$)} & 80.35 {\scriptsize($-7.53$)} & 72.54 {\scriptsize($-11.79$)} & 67.26 {\scriptsize($-14.04$)} & 75.40 {\scriptsize($-10.55$)} \\
\quad w/o $\mathrm{Struct}$ & 89.47 {\scriptsize($-0.82$)} & 87.25 {\scriptsize($-0.63$)} & 81.69 {\scriptsize($-2.64$)} & 79.05 {\scriptsize($-2.25$)} & 84.36 {\scriptsize($-1.59$)} \\
\quad w/o Consist & 90.14 {\scriptsize($-0.15$)} & 87.63 {\scriptsize($-0.25$)} & 84.30 {\scriptsize($-0.03$)} & \textbf{81.30} {\scriptsize(0.00)} & 85.84 {\scriptsize($-0.11$)} \\
\quad w/o Verify & 89.78 {\scriptsize($-0.51$)} & 87.63 {\scriptsize($-0.25$)} & 81.76 {\scriptsize($-2.57$)} & 79.05 {\scriptsize($-2.25$)} & 84.55 {\scriptsize($-1.40$)} \\
\midrule
\multicolumn{6}{l}{\textbf{Qwen2.5-Coder-7B-Instruct}} \\
\ours{} & 87.50 & 84.70 & \textbf{86.05} & \textbf{86.85} & \textbf{86.27} \\
\quad w/o Agree & 81.70 {\scriptsize($-5.80$)} & 83.43 {\scriptsize($-1.27$)} & 77.20 {\scriptsize($-8.85$)} & 74.60 {\scriptsize($-12.25$)} & 79.23 {\scriptsize($-7.04$)} \\
\quad w/o $\mathrm{Struct}$ & 86.87 {\scriptsize($-0.63$)} & 81.35 {\scriptsize($-3.35$)} & 84.90 {\scriptsize($-1.15$)} & 86.81 {\scriptsize($-0.04$)} & 84.98 {\scriptsize($-1.29$)} \\
\quad w/o Consist & 85.89 {\scriptsize($-1.61$)} & \textbf{85.03} {\scriptsize($+0.33$)} & 85.46 {\scriptsize($-0.59$)} & 86.08 {\scriptsize($-0.77$)} & 85.61 {\scriptsize($-0.66$)} \\
\quad w/o Verify & \textbf{87.66} {\scriptsize($+0.16$)} & 83.70 {\scriptsize($-1.00$)} & 85.14 {\scriptsize($-0.91$)} & 86.78 {\scriptsize($-0.07$)} & 85.82 {\scriptsize($-0.45$)} \\
\midrule
\multicolumn{6}{l}{\textbf{Phi-4}} \\
\ours{} & 83.85 & \textbf{79.29} & \textbf{84.25} & 82.73 & \textbf{82.53} \\
\quad w/o Agree & 75.83 {\scriptsize($-8.02$)} & 74.71 {\scriptsize($-4.58$)} & 69.62 {\scriptsize($-14.63$)} & 68.14 {\scriptsize($-14.59$)} & 72.08 {\scriptsize($-10.45$)} \\
\quad w/o $\mathrm{Struct}$ & 83.18 {\scriptsize($-0.67$)} & 75.80 {\scriptsize($-3.49$)} & 84.19 {\scriptsize($-0.06$)} & \textbf{83.39} {\scriptsize($+0.66$)} & 81.64 {\scriptsize($-0.89$)} \\
\quad w/o Consist & 81.90 {\scriptsize($-1.95$)} & 78.13 {\scriptsize($-1.16$)} & 82.90 {\scriptsize($-1.35$)} & 81.37 {\scriptsize($-1.36$)} & 81.08 {\scriptsize($-1.45$)} \\
\quad w/o Verify & \textbf{84.14} {\scriptsize($+0.29$)} & 78.24 {\scriptsize($-1.05$)} & 83.62 {\scriptsize($-0.63$)} & 82.69 {\scriptsize($-0.04$)} & 82.17 {\scriptsize($-0.36$)} \\
\midrule
\multicolumn{6}{l}{\textbf{GPT-6-Luna}} \\
\ours{} & \textbf{77.58} & 75.13 & 79.35 & 77.44 & 77.37 \\
\quad w/o Agree & 73.78 {\scriptsize($-3.80$)} & 74.27 {\scriptsize($-0.86$)} & 71.90 {\scriptsize($-7.45$)} & 68.07 {\scriptsize($-9.37$)} & 72.01 {\scriptsize($-5.36$)} \\
\quad w/o $\mathrm{Struct}$ & 70.43 {\scriptsize($-7.15$)} & 64.54 {\scriptsize($-10.59$)} & 77.04 {\scriptsize($-2.31$)} & 76.10 {\scriptsize($-1.34$)} & 72.03 {\scriptsize($-5.34$)} \\
\quad w/o Consist & 75.77 {\scriptsize($-1.81$)} & \textbf{76.83} {\scriptsize($+1.70$)} & \textbf{80.01} {\scriptsize($+0.66$)} & \textbf{77.48} {\scriptsize($+0.04$)} & \textbf{77.52} {\scriptsize($+0.15$)} \\
\quad w/o Verify & 74.41 {\scriptsize($-3.17$)} & 67.70 {\scriptsize($-7.43$)} & 76.43 {\scriptsize($-2.92$)} & 75.96 {\scriptsize($-1.48$)} & 73.63 {\scriptsize($-3.74$)} \\
\midrule
\multicolumn{6}{l}{\textbf{Average over models}} \\
\ours{} & \textbf{84.80} & 81.75 & \textbf{83.50} & \textbf{82.08} & \textbf{83.03} \\
\quad w/o Agree & 78.19 {\scriptsize($-6.61$)} & 78.19 {\scriptsize($-3.56$)} & 72.81 {\scriptsize($-10.69$)} & 69.52 {\scriptsize($-12.56$)} & 74.68 {\scriptsize($-8.35$)} \\
\quad w/o $\mathrm{Struct}$ & 82.49 {\scriptsize($-2.31$)} & 77.24 {\scriptsize($-4.51$)} & 81.96 {\scriptsize($-1.54$)} & 81.34 {\scriptsize($-0.74$)} & 80.75 {\scriptsize($-2.28$)} \\
\quad w/o Consist & 83.43 {\scriptsize($-1.37$)} & \textbf{81.90} {\scriptsize($+0.15$)} & 83.17 {\scriptsize($-0.33$)} & 81.56 {\scriptsize($-0.52$)} & 82.51 {\scriptsize($-0.52$)} \\
\quad w/o Verify & 84.00 {\scriptsize($-0.80$)} & 79.32 {\scriptsize($-2.43$)} & 81.74 {\scriptsize($-1.76$)} & 81.12 {\scriptsize($-0.96$)} & 81.54 {\scriptsize($-1.49$)} \\
\bottomrule
\end{tabular}
\end{adjustbox}
\end{table*}

\subsection{Effects of Confidence Components}
\label{sec:component_analysis}
Table~\ref{tab:component_ablation} removes one signal at a time from \ours{}, with $\mathrm{Struct}$ reduced to the remaining structural score, and also drops both structural scores, leaving $\mathrm{Agree}$ by itself. Without $\mathrm{Agree}$, AUROC falls in every setting, by 8.35 points on average and by up to 14.63 for Phi-4 on MIMIC-III. Without $\mathrm{Struct}$, it falls in fifteen of the sixteen settings, by 2.28 points on average, and only for Phi-4 on eICU does $\mathrm{Agree}$ alone stay 0.66 points higher. Apart from this setting, neither the execution side nor the structural side on its own matches their combination. Removing $\mathrm{Verify}$ lowers AUROC in fourteen settings, most for GPT-6-Luna on Spider with 7.43 points, where the AUROC of $\mathrm{Agree}$ is 64.54\%. Removing $\mathrm{Consist}$ lowers it in eleven settings and by 0.52 points on average, most for Phi-4 on BIRD with 1.95 points. Among the single signals, removing execution agreement thus costs the most AUROC on each benchmark in the model averages, and the verification gives its largest gain where $\mathrm{Agree}$ alone is lowest.

\begin{table}[tp]
\centering
\caption{AUROC of $\mathrm{Struct}$ and \ours{} and the tie share when only $\mathcal{A}_{x}$ shares clause forms in $\mathrm{Consist}$ and when all $N$ generated queries share them (w/o $\mathcal{A}_{x}$), with the change in parentheses.}
\label{tab:ax_restriction}
\vspace{4pt}
\renewcommand{\baselinestretch}{1}\small
\setlength{\tabcolsep}{5pt}
\renewcommand{\arraystretch}{1.1}
\begin{adjustbox}{max width=\linewidth}
\begin{tabular}{l llll}
\toprule
\textbf{Score} & \textbf{BIRD} & \textbf{Spider} & \textbf{MIMIC-III} & \textbf{eICU} \\
\midrule
\multicolumn{5}{l}{\textbf{Llama-3.1-8B-Instruct}} \\
$\mathrm{Struct}$ & 81.44 & 80.35 & 72.54 & 67.26 \\
\quad w/o $\mathcal{A}_{x}$ & 74.64 {\scriptsize($-6.80$)} & 70.07 {\scriptsize($-10.28$)} & 69.66 {\scriptsize($-2.88$)} & 62.68 {\scriptsize($-4.58$)} \\
\ours{} & 90.29 & 87.88 & 84.33 & 81.30 \\
\quad w/o $\mathcal{A}_{x}$ & 89.63 {\scriptsize($-0.66$)} & 87.45 {\scriptsize($-0.43$)} & 83.41 {\scriptsize($-0.92$)} & 80.24 {\scriptsize($-1.06$)} \\
Tie share & 58.4 & 56.9 & 61.5 & 59.3 \\
\quad w/o $\mathcal{A}_{x}$ & 53.2 {\scriptsize($-5.2$)} & 53.7 {\scriptsize($-3.2$)} & 57.5 {\scriptsize($-4.0$)} & 55.3 {\scriptsize($-4.0$)} \\
\midrule
\multicolumn{5}{l}{\textbf{Qwen2.5-Coder-7B-Instruct}} \\
$\mathrm{Struct}$ & 81.70 & 83.43 & 77.20 & 74.60 \\
\quad w/o $\mathcal{A}_{x}$ & 75.52 {\scriptsize($-6.18$)} & 76.70 {\scriptsize($-6.73$)} & 74.47 {\scriptsize($-2.73$)} & 70.75 {\scriptsize($-3.85$)} \\
\ours{} & 87.50 & 84.70 & 86.05 & 86.85 \\
\quad w/o $\mathcal{A}_{x}$ & 87.23 {\scriptsize($-0.27$)} & 84.69 {\scriptsize($-0.01$)} & 85.78 {\scriptsize($-0.27$)} & 86.89 {\scriptsize($+0.04$)} \\
Tie share & 59.6 & 66.5 & 62.4 & 55.4 \\
\quad w/o $\mathcal{A}_{x}$ & 58.5 {\scriptsize($-1.1$)} & 66.5 {\scriptsize(0.0)} & 60.8 {\scriptsize($-1.6$)} & 57.8 {\scriptsize($+2.4$)} \\
\midrule
\multicolumn{5}{l}{\textbf{Phi-4}} \\
$\mathrm{Struct}$ & 75.83 & 74.71 & 69.62 & 68.14 \\
\quad w/o $\mathcal{A}_{x}$ & 72.07 {\scriptsize($-3.76$)} & 70.61 {\scriptsize($-4.10$)} & 64.38 {\scriptsize($-5.24$)} & 62.82 {\scriptsize($-5.32$)} \\
\ours{} & 83.85 & 79.29 & 84.25 & 82.73 \\
\quad w/o $\mathcal{A}_{x}$ & 83.68 {\scriptsize($-0.17$)} & 79.29 {\scriptsize(0.00)} & 83.27 {\scriptsize($-0.98$)} & 82.17 {\scriptsize($-0.56$)} \\
Tie share & 59.2 & 64.1 & 57.2 & 50.9 \\
\quad w/o $\mathcal{A}_{x}$ & 59.3 {\scriptsize($+0.1$)} & 64.0 {\scriptsize($-0.1$)} & 51.0 {\scriptsize($-6.2$)} & 48.9 {\scriptsize($-2.0$)} \\
\midrule
\multicolumn{5}{l}{\textbf{GPT-6-Luna}} \\
$\mathrm{Struct}$ & 73.78 & 74.27 & 71.90 & 68.07 \\
\quad w/o $\mathcal{A}_{x}$ & 69.55 {\scriptsize($-4.23$)} & 72.30 {\scriptsize($-1.97$)} & 66.92 {\scriptsize($-4.98$)} & 62.44 {\scriptsize($-5.63$)} \\
\ours{} & 77.58 & 75.13 & 79.35 & 77.44 \\
\quad w/o $\mathcal{A}_{x}$ & 77.43 {\scriptsize($-0.15$)} & 75.14 {\scriptsize($+0.01$)} & 79.35 {\scriptsize(0.00)} & 77.36 {\scriptsize($-0.08$)} \\
Tie share & 65.2 & 67.1 & 61.1 & 56.8 \\
\quad w/o $\mathcal{A}_{x}$ & 65.2 {\scriptsize(0.0)} & 67.1 {\scriptsize(0.0)} & 61.1 {\scriptsize(0.0)} & 56.7 {\scriptsize($-0.1$)} \\
\bottomrule
\end{tabular}
\end{adjustbox}
\end{table}

\subsection{Restriction to Execution-Agreeing Queries}
\label{sec:ax_restriction}
In $\mathrm{Consist}$, only the queries in $\mathcal{A}_{x}$ share clause forms, and every other generated query counts as a distinct form. Table~\ref{tab:ax_restriction} compares this with letting all $N$ generated queries share clause forms, as MPS does, with $\mathrm{Agree}$ and $\mathrm{Verify}$ unchanged. Across all settings, this choice raises the AUROC of $\mathrm{Struct}$ by 1.97 to 10.28 points. The full confidence gains up to 1.06 points in twelve settings, is unchanged in two, and loses no more than 0.04 in the other two, since $\mathrm{Agree}$ carries the weight $\lambda=0.60$. The tie share is the fraction of correct and incorrect prediction pairs with equal $\mathrm{Agree}$ that the confidence orders correctly, with tied confidences counting one half, so $\mathrm{Agree}$ by itself scores 50\%. Without the restriction, this share falls in ten settings, most for Phi-4 on MIMIC-III from 57.2\% to 51.0\% and by 3.2 to 5.2 points for Llama-3.1 on all four benchmarks. With the restriction, the share exceeds 50\% in all sixteen settings. Comparing clauses only within $\mathcal{A}_{x}$ therefore improves the ordering of predictions that execution agreement alone cannot separate.

The clause forms that $\hat{y}$ shares with queries of other results account for this difference. Pooling all sixteen settings, the least repeated clause of $\hat{y}$ counted only over these queries gives an AUROC of 45.14\%, so recurrence among them points to an incorrect prediction more often than to a correct one. For 33.3\% of the questions, every clause of $\hat{y}$ appears in three or more of the five generated queries. Among them, 76.6\% are correct when these repetitions come from at least three execution-agreeing queries and 22.5\% otherwise, and the latter case accounts for 26.0\% of the errors with recurring clauses.

\begin{table}[t]
\centering
\caption{AUROC of \ours{} and of its variant with the two structural scores replaced by their online mid-ranks, with the change in parentheses.}
\label{tab:online}
\vspace{4pt}
\renewcommand{\baselinestretch}{1}\small
\setlength{\tabcolsep}{5pt}
\renewcommand{\arraystretch}{1.1}
\begin{adjustbox}{max width=\linewidth}
\begin{tabular}{l llll}
\toprule
\textbf{Method} & \textbf{BIRD} & \textbf{Spider} & \textbf{MIMIC-III} & \textbf{eICU} \\
\midrule
\multicolumn{5}{l}{\textbf{Llama-3.1-8B-Instruct}} \\
\ours{} & 90.29 & 87.88 & 84.33 & 81.30 \\
\quad w/ online mid-ranks & 89.97 {\scriptsize($-0.32$)} & 87.55 {\scriptsize($-0.33$)} & 84.47 {\scriptsize($+0.14$)} & 81.13 {\scriptsize($-0.17$)} \\
\midrule
\multicolumn{5}{l}{\textbf{Qwen2.5-Coder-7B-Instruct}} \\
\ours{} & 87.50 & 84.70 & 86.05 & 86.85 \\
\quad w/ online mid-ranks & 87.81 {\scriptsize($+0.31$)} & 85.15 {\scriptsize($+0.45$)} & 86.62 {\scriptsize($+0.57$)} & 87.12 {\scriptsize($+0.27$)} \\
\midrule
\multicolumn{5}{l}{\textbf{Phi-4}} \\
\ours{} & 83.85 & 79.29 & 84.25 & 82.73 \\
\quad w/ online mid-ranks & 84.12 {\scriptsize($+0.27$)} & 79.58 {\scriptsize($+0.29$)} & 84.81 {\scriptsize($+0.56$)} & 83.30 {\scriptsize($+0.57$)} \\
\midrule
\multicolumn{5}{l}{\textbf{GPT-6-Luna}} \\
\ours{} & 77.58 & 75.13 & 79.35 & 77.44 \\
\quad w/ online mid-ranks & 78.11 {\scriptsize($+0.53$)} & 75.61 {\scriptsize($+0.48$)} & 79.67 {\scriptsize($+0.32$)} & 78.00 {\scriptsize($+0.56$)} \\
\bottomrule
\end{tabular}
\end{adjustbox}
\end{table}

\subsection{Online Ranking of the Structural Scores}
\label{sec:online_analysis}
This analysis examines whether the equal weights in Eq.~\eqref{eq:structural_score} remain valid for a deployed system, which receives unlabeled questions one at a time from several databases and therefore cannot standardize the two structural scores, whose ranges differ, in advance. Each structural score is replaced by its mid-rank among the questions observed so far, the fraction with a lower value with ties counted as one half~\citep{gangrade2021online}, and the questions of all benchmarks form one shuffled stream per model. Table~\ref{tab:online} shows that AUROC changes by $-0.33$ to $+0.57$ points, in both directions and by at most a quarter of the 2.28 points that $\mathrm{Struct}$ adds on average, so the two scores can be combined online without rescaling.

\begin{figure*}[t]
\centering
\includegraphics[width=\textwidth]{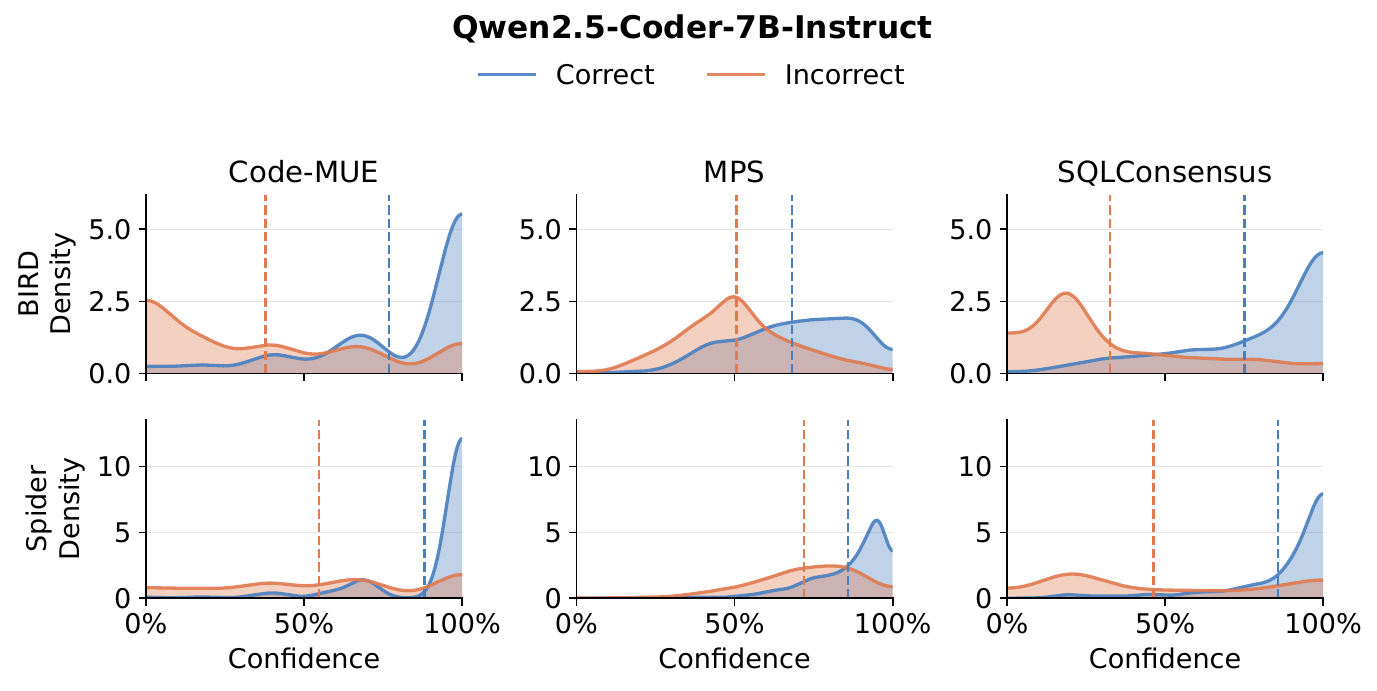}
\caption{Confidence distributions of correct and incorrect predictions for Code-MUE, MPS, and \ours{} with Qwen2.5-Coder on BIRD and Spider. Dashed lines mark the class means.}
\label{fig:confidence_distributions}
\end{figure*}

\subsection{Confidence Distributions}
\label{sec:confidence_distributions}
Figure~\ref{fig:confidence_distributions} shows the confidence of correct and incorrect predictions with Qwen2.5-Coder, for which Code-MUE is the strongest baseline on Spider. Code-MUE gives its highest confidence whenever the generated queries form a single execution group, so 11.0\% of its errors on BIRD and 19.5\% on Spider reach at least 0.9. MPS concentrates both classes in the upper middle range, with class means 0.17 and 0.14 apart, and on BIRD 2.5\% of its errors and 11.8\% of the correct ones attain 0.9. \ours{} places most errors at low confidence and separates the two means by 0.43 and 0.39, the largest gap of the three. At a threshold of 0.9 it accepts 3.4\% and 17.5\% of its errors but 41.4\% and 63.0\% of the correct ones. Reading only results thus keeps errors at high confidence, reading only clauses also holds back correct predictions, and their combination separates the two classes most widely.

\subsection{Discrimination Across Query Characteristics}
\label{sec:query_characteristics}
\paragraph{Query Difficulty}
Table~\ref{tab:difficulty} reports the AUROC within the difficulty levels of BIRD and within the hardness levels that the official Spider evaluation assigns to the reference SQL, averaged over the four models. The advantage of \ours{} does not come from the easier questions. Its AUROC decreases as the level rises, yet it remains the highest in 26 of the 28 combinations of model and level, and on BIRD its margin over the strongest baseline is largest on the challenging questions, at 6.96 to 11.48 points across the models. These questions have the lowest accuracy, 30.83\% on average, and thus the most incorrect predictions to flag.
\begin{table*}[t]
\centering
\caption{AUROC by difficulty level of BIRD and hardness level of Spider. Bold marks the highest AUROC in each column.}
\label{tab:difficulty}
\renewcommand{\baselinestretch}{1}\small
\setlength{\tabcolsep}{4pt}
\renewcommand{\arraystretch}{1.1}
\begin{adjustbox}{max width=\textwidth}
\begin{tabular}{l ccc cccc}
\toprule
\multirow{2}{*}{\textbf{Method}} & \multicolumn{3}{c}{\textbf{BIRD}} & \multicolumn{4}{c}{\textbf{Spider}} \\
\cmidrule(lr){2-4}\cmidrule(lr){5-8}
& Simple & Moderate & Challenging & Easy & Medium & Hard & Extra \\
\midrule
P(True) & 64.81 & 65.39 & 59.38 & 78.48 & 69.88 & 63.65 & 56.66 \\
Verbal Confidence & 58.05 & 58.12 & 58.62 & 62.29 & 62.61 & 59.35 & 55.87 \\
Semantic Entropy & 66.88 & 65.71 & 53.33 & 67.36 & 66.09 & 62.97 & 53.53 \\
MPS & 70.47 & 68.55 & 62.02 & 75.87 & 74.12 & 69.56 & 60.56 \\
Execution Consistency & 76.83 & 73.66 & 68.21 & 73.00 & 74.74 & 71.24 & 70.63 \\
Schema Consistency & 68.10 & 65.22 & 61.28 & 64.48 & 64.25 & 63.16 & 58.75 \\
Averaged Consistency & 76.11 & 73.94 & 68.60 & 72.84 & 73.50 & 71.18 & 68.22 \\
SAC-Avg & 65.31 & 65.51 & 61.63 & 54.82 & 56.47 & 66.14 & 56.85 \\
SAC-Prod & 67.02 & 66.71 & 62.89 & 61.48 & 61.21 & 67.25 & 58.98 \\
DINCO & 65.63 & 65.58 & 60.85 & 68.56 & 65.34 & 62.69 & 54.67 \\
Code-MUE & 75.68 & 73.95 & 72.35 & 73.27 & 73.21 & 70.76 & 71.06 \\
\ours{} (Ours) & \textbf{84.31} & \textbf{82.61} & \textbf{81.57} & \textbf{83.31} & \textbf{82.61} & \textbf{78.73} & \textbf{74.80} \\
\bottomrule
\end{tabular}
\end{adjustbox}
\end{table*}

\begin{table}[t]
\centering
\caption{AUROC margin of \ours{} over the strongest baseline on the questions whose reference SQL contains each construct (w/) or not (w/o).}
\label{tab:structure}
\vspace{4pt}
\renewcommand{\baselinestretch}{1}\small
\setlength{\tabcolsep}{4pt}
\renewcommand{\arraystretch}{1.1}
\begin{adjustbox}{max width=\linewidth}
\begin{tabular}{l cc cc cc cc}
\toprule
\multirow{2}{*}{\textbf{Construct}} & \multicolumn{2}{c}{\textbf{BIRD}} & \multicolumn{2}{c}{\textbf{Spider}} & \multicolumn{2}{c}{\textbf{MIMIC-III}} & \multicolumn{2}{c}{\textbf{eICU}} \\
\cmidrule(lr){2-3}\cmidrule(lr){4-5}\cmidrule(lr){6-7}\cmidrule(lr){8-9}
& w/ & w/o & w/ & w/o & w/ & w/o & w/ & w/o \\
\midrule
Join & 8.64 & 8.14 & 3.80 & 7.76 & 5.64 & 6.59 & 7.83 & 1.58 \\
Nested query & 8.17 & 8.32 & 8.15 & 7.16 & 5.46 & 7.79 & 6.95 & 0.64 \\
Aggregation & 5.37 & 9.79 & 5.05 & 10.00 & 2.54 & 7.58 & 1.58 & 10.68 \\
ORDER BY with LIMIT & 3.83 & 9.22 & 2.32 & 8.76 & 6.79 & 4.24 & 10.33 & 4.63 \\
\bottomrule
\end{tabular}
\end{adjustbox}
\end{table}

\paragraph{SQL Structure}
Table~\ref{tab:structure} splits the questions of the four benchmarks by whether the reference SQL contains each construct and reports the AUROC margin of \ours{} with the same averaging. Questions without a reference SQL are left out of this split. Joins and nested queries are not the source of this advantage, since the margin of \ours{} over the strongest baseline stays positive on every benchmark with and without them. A final ORDER BY with LIMIT reduces it on BIRD and Spider but widens it on MIMIC-III and eICU. Aggregation is the one construct that narrows the margin everywhere, by 4.42 to 9.10 points. On these questions, the AUROC of $\mathrm{Agree}$ and $\mathrm{Consist}$ falls by 2.49 to 8.64 points, while that of Code-MUE changes by at most 2.99.

\begin{figure}[t]
\centering
\includegraphics[width=0.85\linewidth]{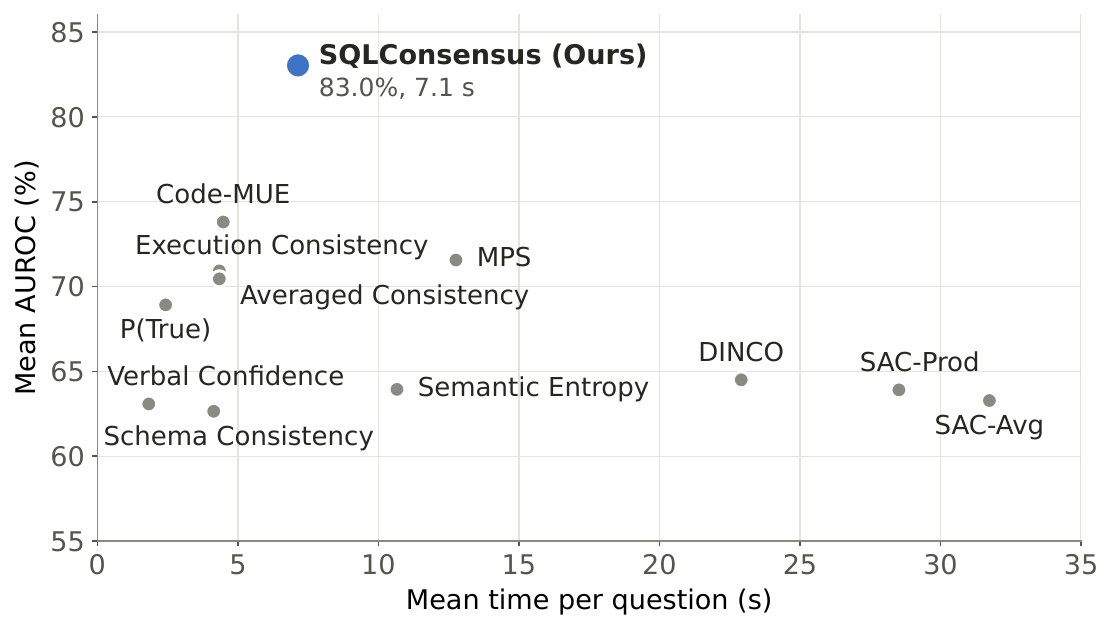}
\caption{Mean time per question and mean AUROC over the sixteen settings of each method.}
\label{fig:latency}
\end{figure}

\subsection{Latency}
\label{sec:latency}
Figure~\ref{fig:latency} plots the mean time that each method needs per question against its mean AUROC over the sixteen settings. Three separate subsets of 100 test questions are drawn at random from every benchmark, and a method runs on the subsets sequentially with the decoding settings of the main experiments, on two NVIDIA L40S GPUs. The measurement covers every step from receiving a question to returning the prediction and its confidence. Each time averages the 300 questions of a benchmark, then the four benchmarks, and then the four models, with GPT-6-Luna queried through the OpenAI API.

\ours{} averages 7.14 seconds per question, below Semantic Entropy at 10.66, DINCO at 22.91, and SAC at 28.52 to 31.74. Execution Consistency and Code-MUE draw the same five queries and need 4.34 and 4.48, so the clause comparison and the validation of \ours{} add about three seconds. These three seconds raise AUROC by 8.6 points on average over the better of the two baselines. Averaged Consistency reuses the queries and executions of Execution Consistency and needs the same time. Verbal Confidence and P(True) generate a single answer and finish in 1.83 and 2.43. MPS needs 12.76 seconds online and, before its first prediction, a calibration on 1,000 training questions per benchmark that lasts 13.11 hours for Llama-3.1, 9.35 for Qwen2.5-Coder, and 27.14 for Phi-4.

\section{Limitations}
\label{sec:limitations}

\ours{} relies on generating and executing additional queries on the target database. Where privacy rules or operational load prevent running model-generated SQL against the database, as can happen with clinical records, the execution agreement is unavailable, and so is the clause consistency, which compares clause forms only among execution-agreeing queries, leaving only the validation score. Even where execution is possible, the five additional queries and the verification call make the estimate slower than a single-answer method.

The restriction to execution-agreeing queries separates predictions only when the generated queries disagree in their results. When every generated query returns the result of the prediction, $\mathcal{A}_{x}$ contains all of them and the restriction has no effect, and when these queries also share every clause form, both $\mathrm{Agree}$ and $\mathrm{Consist}$ reach their maximum. An error that the queries repeat in both result and structure is then indistinguishable from a correct prediction by agreement, and only the validation score can lower its confidence.

The evaluation covers SQLite databases and English questions, and other SQL dialects such as PostgreSQL and Snowflake as well as large enterprise schemas remain untested. The confidence also ranks predictions without being a probability of correctness, so setting an acceptance threshold from it needs a separate calibration step.
\section{Conclusion}
\label{sec:conclusion}

We proposed \ours{} for confidence estimation in Text-to-SQL, where an incorrect query often executes and returns plausible rows. \ours{} combines structure and execution, comparing clause forms only among the generated queries that return the prediction's result and verifying the prediction clause by clause against the question. Across four LLMs on BIRD, Spider, and EHRSQL, it gave the highest AUROC in all sixteen settings, 7.0 points above the strongest baseline on average, and the fewest errors among its 10\% most confident predictions in all but two settings. Removing either signal lowered AUROC, so structure and execution complement each other when clauses are compared within the execution-agreeing queries.

Extending \ours{} to databases that cannot be queried directly, to SQL dialects beyond SQLite, and to a calibrated probability of correctness remains future work.

\section*{CRediT authorship contribution statement}
\textbf{Jaeyun Park:} Conceptualization, Formal analysis, Investigation, Methodology, Software, Validation, Visualization, Writing -- original draft, Writing -- review \& editing. \textbf{Yongbin Choi:} Conceptualization, Investigation, Writing -- review \& editing. \textbf{Donghee Choi:} Funding acquisition, Supervision, Writing -- review \& editing.
\textbf{Mujeen Sung:} Conceptualization, Funding acquisition, Project administration, Resources, Supervision, Writing -- review \& editing.

\section*{Declaration of Competing Interest}
The authors declare that they have no known competing financial interests or personal relationships that could have appeared to influence the work reported in this paper.

\section*{Funding}
This work was supported by the Institute of Information \& Communications Technology
Planning \& Evaluation (IITP) grants funded by the Korea government (MSIT)
[IITP-2026-RS-2024-00438239, Information Technology Research Center (ITRC);
RS-2024-00509257, Global AI Frontier Lab; IITP-2026-RS-2026-25615271, AI Star
Fellowship Support Program]; the National Research Foundation of Korea (NRF) grants
funded by the Korea government (MSIT) [RS-2025-16072823; RS-2026-25602799;
RS-2026-25604981]; and the K-On-Device AI Semiconductor R\&D Program funded by the
Ministry of Trade, Industry and Energy (MOTIE, Korea) [RS-2026-25620710]. The funding sources had no involvement in the study design, the collection, analysis, and interpretation of data, the writing of the report, or the decision to submit the article for publication.

\section*{Data availability}
The code is available at \url{https://github.com/ldi-kyunghee/SQLConsensus}. BIRD, Spider, and EHRSQL are publicly available from their original releases.

\section*{Declaration of generative AI and AI-assisted technologies in the manuscript preparation process}
During the preparation of this work the authors used Claude in order to improve language and readability. After using this tool/service, the authors reviewed and edited the content as needed and take full responsibility for the content of the publication.

\bibliography{citation}
\clearpage

\clearpage
\end{document}